%% file: main.tex
\documentclass{article}

\pdfoutput=1
\usepackage{microtype}
\usepackage{graphicx}
\usepackage{booktabs}
\usepackage{amsmath}
\usepackage{amssymb}
\usepackage{mathtools}
\usepackage{amsthm}
\usepackage{hyperref}

\usepackage[preprint]{icml2027}

\makeatletter
\renewcommand{\printAffiliationsAndNotice}[1]{\global\icml@noticeprintedtrue
  \stepcounter{@affiliationcounter}
  {\let\thefootnote\relax\footnotetext{\hspace*{-\footnotesep}\ificmlshowauthors #1\fi
      \forloop{@affilnum}{1}{\value{@affilnum} < \value{@affiliationcounter}}{
        \ifnum\value{@affilnum}>1\par\hspace*{-\footnotesep}\fi\textsuperscript{\arabic{@affilnum}}
        \csname @affilname\the@affilnum\endcsname.
      }

      \vspace{3pt}
      \Notice@String
    }
  }
}
\makeatother

\hypersetup{
  pdftitle={GALA: Global Amortized Latent Attention for KV Cache Compression},
  pdfauthor={Guang Yang, Fengchen Liu},
  pdfsubject={},
  pdfkeywords={KV Cache Compression, Latent Attention, Looped Transformers, FP8 Quantization, Mixture of Experts},
  pdfcreator={},
  pdfproducer={}
}

\theoremstyle{plain}
\newtheorem{theorem}{Theorem}[section]
\newtheorem{proposition}[theorem]{Proposition}

\theoremstyle{definition}

\theoremstyle{remark}

\input{numbers.tex}

\icmltitlerunning{GALA: Global Amortized Latent Attention for KV Cache Compression}

\begin{document}

\twocolumn[
\icmltitle{GALA: Global Amortized Latent Attention for KV Cache Compression}

\begin{icmlauthorlist}
\icmlauthor{Guang Yang}{ucla}
\icmlauthor{Fengchen Liu}{ucb}
\end{icmlauthorlist}

\icmlaffiliation{ucla}{University of California, Los Angeles, Los Angeles, CA, USA}
\icmlaffiliation{ucb}{University of California, Berkeley, Berkeley, CA, USA}

\icmlkeywords{KV Cache Compression, Latent Attention, Looped Transformers, FP8 Quantization, Mixture of Experts}

\vskip 0.3in
]

\printAffiliationsAndNotice{}

\begin{abstract}
\input{sections/0_abstract.tex}
\end{abstract}

\input{sections/1_intro.tex}
\input{sections/2_related.tex}
\input{sections/3_prelim.tex}
\input{sections/4_method.tex}
\input{sections/5_experiments.tex}
\input{sections/6_discussion_conclusion.tex}

\bibliography{references}
\bibliographystyle{icml2027_gala}

\newpage
\input{sections/appendix.tex}

\end{document}

%% file: numbers.tex
\newcommand{\ModelTotalParamsB}{26.40}
\newcommand{\ModelActiveParamsB}{3.4}
\newcommand{\ModelPhysLayers}{24}
\newcommand{\ModelEffLayers}{48}
\newcommand{\ModelLoopPasses}{3}
\newcommand{\ModelFullPhysLayers}{4}
\newcommand{\ModelFullVisits}{8}

\newcommand{\ModelQueryHeads}{24}
\newcommand{\ModelKVHeads}{8}
\newcommand{\ModelHeadDim}{128}
\newcommand{\ModelExpertsTotal}{128}
\newcommand{\ModelExpertsActive}{8}
\newcommand{\ModelKVFlatDim}{2048}
\newcommand{\ModelMoeTensorsFrozen}{176}
\newcommand{\ModelTotalTensors}{1269}
\newcommand{\ModelArtifactGiB}{18.21}
\newcommand{\GalaBaseDim}{512}
\newcommand{\GalaStageDim}{192}
\newcommand{\GalaEffDim}{704}
\newcommand{\GalaParamsM}{15.73}
\newcommand{\GalaParamsPct}{0.060}
\newcommand{\GalaMatrices}{25}
\newcommand{\LoraParamsM}{8.26}
\newcommand{\LoraMergedLayers}{48}
\newcommand{\RouterParamsM}{7.08}
\newcommand{\RouterParamsPct}{0.027}
\newcommand{\TotalTrainParamsM}{23.99}
\newcommand{\TotalTrainParamsPct}{0.091}
\newcommand{\MlaFourParamsM}{16.78}
\newcommand{\MlaFiveParamsM}{12.58}
\newcommand{\LoopSixParamsM}{15.73}
\newcommand{\KvBaseBfSixteen}{36.00}
\newcommand{\KvBaseFpEight}{18.00}
\newcommand{\KvMlaFour}{4.50}
\newcommand{\KvMlaFive}{3.38}
\newcommand{\KvLoopSix}{3.00}
\newcommand{\KvGalaEight}{2.25}

\newcommand{\ProbeMlaFourKl}{0.01369}

\newcommand{\ProbeMlaFourRmseMean}{0.1850}
\newcommand{\ProbeMlaFourRmseDownMean}{0.1876}
\newcommand{\ProbeMlaFourRmseMax}{0.2392}
\newcommand{\ProbeMlaFourRmseVZero}{0.1672}
\newcommand{\ProbeMlaFourRmseVOne}{0.1888}
\newcommand{\ProbeMlaFourRmseVTwo}{0.1597}
\newcommand{\ProbeMlaFourRmseVThree}{0.1956}
\newcommand{\ProbeMlaFourRmseVFour}{0.1671}
\newcommand{\ProbeMlaFourRmseVFive}{0.1941}
\newcommand{\ProbeMlaFourRmseVSix}{0.1686}
\newcommand{\ProbeMlaFourRmseVSeven}{0.2392}
\newcommand{\ProbeMlaFiveKl}{0.02020}

\newcommand{\ProbeMlaFiveRmseMean}{0.2316}
\newcommand{\ProbeMlaFiveRmseDownMean}{0.2336}
\newcommand{\ProbeMlaFiveRmseMax}{0.2949}
\newcommand{\ProbeMlaFiveRmseVZero}{0.2172}
\newcommand{\ProbeMlaFiveRmseVOne}{0.2365}
\newcommand{\ProbeMlaFiveRmseVTwo}{0.2027}
\newcommand{\ProbeMlaFiveRmseVThree}{0.2421}
\newcommand{\ProbeMlaFiveRmseVFour}{0.2088}
\newcommand{\ProbeMlaFiveRmseVFive}{0.2394}
\newcommand{\ProbeMlaFiveRmseVSix}{0.2109}
\newcommand{\ProbeMlaFiveRmseVSeven}{0.2949}
\newcommand{\ProbeLoopSixKl}{0.01736}

\newcommand{\ProbeLoopSixRmseMean}{0.2164}
\newcommand{\ProbeLoopSixRmseDownMean}{0.2234}
\newcommand{\ProbeLoopSixRmseMax}{0.2996}
\newcommand{\ProbeLoopSixRmseVZero}{0.1672}
\newcommand{\ProbeLoopSixRmseVOne}{0.1519}
\newcommand{\ProbeLoopSixRmseVTwo}{0.1277}
\newcommand{\ProbeLoopSixRmseVThree}{0.2868}
\newcommand{\ProbeLoopSixRmseVFour}{0.2198}
\newcommand{\ProbeLoopSixRmseVFive}{0.2996}
\newcommand{\ProbeLoopSixRmseVSix}{0.2388}
\newcommand{\ProbeLoopSixRmseVSeven}{0.2392}
\newcommand{\ProbeGalaKl}{0.01964}

\newcommand{\ProbeGalaRmseMean}{0.2309}
\newcommand{\ProbeGalaRmseDownMean}{0.2476}
\newcommand{\ProbeGalaRmseMax}{0.2804}
\newcommand{\ProbeGalaRmseVZero}{0.1141}
\newcommand{\ProbeGalaRmseVOne}{0.2516}
\newcommand{\ProbeGalaRmseVTwo}{0.2140}
\newcommand{\ProbeGalaRmseVThree}{0.2726}
\newcommand{\ProbeGalaRmseVFour}{0.2258}
\newcommand{\ProbeGalaRmseVFive}{0.2694}
\newcommand{\ProbeGalaRmseVSix}{0.2197}
\newcommand{\ProbeGalaRmseVSeven}{0.2804}

\newcommand{\ProbeGalaRtwoMean}{82.0}
\newcommand{\ProbeGalaRtwoDownMin}{74.9}
\newcommand{\ProbeGalaRtwoDownMax}{83.3}
\newcommand{\ProbeGalaRtwoDownMean}{79.8}
\newcommand{\ProbeGalaRtwoVZero}{97.21}
\newcommand{\ProbeGalaRtwoVOne}{80.65}
\newcommand{\ProbeGalaRtwoVTwo}{83.26}
\newcommand{\ProbeGalaRtwoVThree}{74.90}
\newcommand{\ProbeGalaRtwoVFour}{80.64}
\newcommand{\ProbeGalaRtwoVFive}{75.13}
\newcommand{\ProbeGalaRtwoVSix}{83.01}
\newcommand{\ProbeGalaRtwoVSeven}{80.95}
\newcommand{\PtwoBaseAvgSix}{81.69}
\newcommand{\PtwoBaseDeltaSix}{+0.00}
\newcommand{\PtwoBaseMmlu}{79.60}
\newcommand{\PtwoBaseGpqa}{44.64}
\newcommand{\PtwoBaseGsm}{78.0}
\newcommand{\PtwoBaseCyberMetric}{93.00}
\newcommand{\PtwoBaseSecQaLp}{99.09}
\newcommand{\PtwoBaseSecQaGen}{96.0}
\newcommand{\PtwoBaseSecBenchEn}{81.00}
\newcommand{\PtwoBaseSecBenchZh}{92.80}
\newcommand{\PtwoBaseNiah}{3/3}
\newcommand{\PtwoMlaFourAvgSix}{80.69}
\newcommand{\PtwoMlaFourDeltaSix}{-1.00}
\newcommand{\PtwoMlaFourMmlu}{78.40}
\newcommand{\PtwoMlaFourGpqa}{42.63}
\newcommand{\PtwoMlaFourGsm}{68.0}
\newcommand{\PtwoMlaFourCyberMetric}{93.20}
\newcommand{\PtwoMlaFourSecQaLp}{99.09}
\newcommand{\PtwoMlaFourSecQaGen}{96.0}
\newcommand{\PtwoMlaFourSecBenchEn}{79.00}
\newcommand{\PtwoMlaFourSecBenchZh}{91.80}
\newcommand{\PtwoMlaFourNiah}{3/3}
\newcommand{\PtwoLoopSixAvgSix}{79.40}
\newcommand{\PtwoLoopSixDeltaSix}{-2.29}
\newcommand{\PtwoLoopSixMmlu}{77.20}
\newcommand{\PtwoLoopSixGpqa}{39.73}
\newcommand{\PtwoLoopSixGsm}{66.0}
\newcommand{\PtwoLoopSixCyberMetric}{91.60}
\newcommand{\PtwoLoopSixSecQaLp}{99.09}
\newcommand{\PtwoLoopSixSecQaGen}{94.0}
\newcommand{\PtwoLoopSixSecBenchEn}{76.80}
\newcommand{\PtwoLoopSixSecBenchZh}{92.00}
\newcommand{\PtwoLoopSixNiah}{3/3}
\newcommand{\PtwoGalaPilotAvgSix}{80.21}
\newcommand{\PtwoGalaPilotDeltaSix}{-1.47}
\newcommand{\PtwoGalaPilotMmlu}{77.40}
\newcommand{\PtwoGalaPilotGpqa}{42.19}
\newcommand{\PtwoGalaPilotGsm}{66.0}
\newcommand{\PtwoGalaPilotCyberMetric}{92.20}
\newcommand{\PtwoGalaPilotSecQaLp}{99.09}
\newcommand{\PtwoGalaPilotSecQaGen}{96.0}
\newcommand{\PtwoGalaPilotSecBenchEn}{78.00}
\newcommand{\PtwoGalaPilotSecBenchZh}{92.40}
\newcommand{\PtwoGalaPilotNiah}{3/3}
\newcommand{\PtwoGalaMinusLoopAvg}{+0.81}
\newcommand{\PtwoGalaMinusLoopGpqa}{+2.46}

\newcommand{\SthreeTotalTokB}{1.04}
\newcommand{\SthreeKlEnd}{0.0397}

\newcommand{\SthreeAvgSix}{80.63}
\newcommand{\SthreeDeltaSix}{-1.06}
\newcommand{\SthreeMmlu}{77.00}
\newcommand{\SthreeGpqa}{43.30}
\newcommand{\SthreeGsm}{68.0}
\newcommand{\SthreeCyberMetric}{92.80}
\newcommand{\SthreeSecQaLp}{99.09}
\newcommand{\SthreeSecQaGen}{94.0}
\newcommand{\SthreeSecBenchEn}{78.80}
\newcommand{\SthreeSecBenchZh}{92.80}
\newcommand{\SthreeBfcl}{59.38}
\newcommand{\SthreeBfclSimple}{57.5}
\newcommand{\SthreeBfclMult}{30.0}
\newcommand{\SthreeBfclPar}{60.0}
\newcommand{\SthreeBfclIrrel}{90.0}
\newcommand{\SthreeNiah}{3/3}
\newcommand{\BaseBfclAvg}{80.63}
\newcommand{\BaseBfclSimple}{80.0}
\newcommand{\BaseBfclMult}{70.0}
\newcommand{\BaseBfclPar}{82.5}
\newcommand{\BaseBfclIrrel}{90.0}
\newcommand{\GalaPtMatchAvgSix}{80.98}
\newcommand{\GalaPtMatchDeltaSix}{-0.71}
\newcommand{\GalaPtRetentionPct}{99.1}
\newcommand{\GalaPtMatchMmlu}{77.60}
\newcommand{\GalaPtMatchGpqa}{43.30}
\newcommand{\GalaPtMatchGsm}{66.0}
\newcommand{\GalaPtMatchCyberMetric}{93.40}
\newcommand{\GalaPtMatchSecQaLp}{98.18}
\newcommand{\GalaPtMatchSecQaGen}{96.0}
\newcommand{\GalaPtMatchSecBenchEn}{80.20}
\newcommand{\GalaPtMatchSecBenchZh}{93.20}
\newcommand{\GalaPtMatchBfcl}{84.38}

\newcommand{\GalaPtMatchBfclSimple}{87.5}
\newcommand{\GalaPtMatchBfclMult}{82.5}
\newcommand{\GalaPtMatchBfclPar}{77.5}
\newcommand{\GalaPtMatchBfclIrrel}{90.0}
\newcommand{\GalaFullSecQaGen}{96.36}
\newcommand{\GalaFullSecBenchEn}{81.38}
\newcommand{\GalaFullBfcl}{83.00}
\newcommand{\GalaFullBfclSimple}{87.0}
\newcommand{\GalaFullBfclMult}{78.0}
\newcommand{\GalaFullBfclPar}{77.0}
\newcommand{\GalaFullBfclIrrel}{90.0}
\newcommand{\GalaFullNiah}{3/3}
\newcommand{\BaseCtiRcm}{39.0}
\newcommand{\GalaCtiRcm}{56.0}

\newcommand{\BaseCtiAte}{18.7}
\newcommand{\GalaCtiAte}{12.9}
\newcommand{\RouterAvgSix}{80.53}
\newcommand{\RouterDeltaSix}{-1.16}

\newcommand{\RouterMmlu}{77.80}
\newcommand{\RouterGpqa}{42.19}
\newcommand{\RouterCyberMetric}{93.00}
\newcommand{\RouterSecQaLp}{98.18}
\newcommand{\RouterSecBenchEn}{80.40}
\newcommand{\RouterSecBenchZh}{91.60}
\newcommand{\RouterSecQaGen}{98.0}
\newcommand{\RouterGsm}{80.0}
\newcommand{\RouterBfcl}{78.12}
\newcommand{\RouterBfclSimple}{75.0}
\newcommand{\RouterBfclMult}{75.0}
\newcommand{\RouterBfclPar}{75.0}
\newcommand{\RouterBfclIrrel}{87.5}
\newcommand{\RouterNiah}{3/3}
\newcommand{\RouterBaseCtiRcm}{35.5}
\newcommand{\RouterCtiRcm}{54.5}
\newcommand{\RouterBaseCtiAte}{18.9}
\newcommand{\RouterCtiAte}{18.8}
\newcommand{\AblFrozenBnAvgSix}{80.40}
\newcommand{\AblFrozenBnMmlu}{77.00}
\newcommand{\AblFrozenBnGpqa}{40.62}
\newcommand{\AblFrozenBnGsm}{78.0}
\newcommand{\AblFrozenBnCyberMetric}{93.00}
\newcommand{\AblFrozenBnSecQaLp}{98.18}
\newcommand{\AblFrozenBnSecBenchEn}{79.80}
\newcommand{\AblFrozenBnSecBenchZh}{93.80}
\newcommand{\AblFrozenBnBfcl}{70.00}
\newcommand{\AblLowKlAvgSix}{80.48}
\newcommand{\AblLowKlMmlu}{77.20}
\newcommand{\AblLowKlGpqa}{41.29}
\newcommand{\AblLowKlGsm}{78.0}
\newcommand{\AblLowKlCyberMetric}{93.00}
\newcommand{\AblLowKlSecQaLp}{98.18}
\newcommand{\AblLowKlSecBenchEn}{79.80}
\newcommand{\AblLowKlSecBenchZh}{93.40}
\newcommand{\AblLowKlBfcl}{70.63}
\newcommand{\AblGentleAvgSix}{80.70}
\newcommand{\AblGentleMmlu}{76.80}
\newcommand{\AblGentleGpqa}{42.41}
\newcommand{\AblGentleGsm}{80.0}
\newcommand{\AblGentleCyberMetric}{93.60}
\newcommand{\AblGentleSecQaLp}{98.18}
\newcommand{\AblGentleSecBenchEn}{80.40}
\newcommand{\AblGentleSecBenchZh}{92.80}
\newcommand{\AblGentleBfcl}{73.75}
\newcommand{\AblAnchorAvgSix}{81.05}
\newcommand{\AblAnchorMmlu}{76.40}
\newcommand{\AblAnchorGpqa}{43.30}
\newcommand{\AblAnchorGsm}{72.0}
\newcommand{\AblAnchorCyberMetric}{93.40}
\newcommand{\AblAnchorSecQaLp}{98.18}
\newcommand{\AblAnchorSecBenchEn}{80.80}
\newcommand{\AblAnchorSecBenchZh}{94.20}
\newcommand{\AblAnchorBfcl}{73.75}
\newcommand{\AblSoupAvgSix}{80.65}
\newcommand{\AblSoupMmlu}{77.00}
\newcommand{\AblSoupGpqa}{41.74}
\newcommand{\AblSoupGsm}{84.0}
\newcommand{\AblSoupCyberMetric}{93.20}
\newcommand{\AblSoupSecQaLp}{98.18}
\newcommand{\AblSoupSecBenchEn}{80.40}
\newcommand{\AblSoupSecBenchZh}{93.40}
\newcommand{\AblSoupBfcl}{75.00}
\newcommand{\AblBalancedAvgSix}{80.94}
\newcommand{\AblBalancedMmlu}{77.00}
\newcommand{\AblBalancedGpqa}{43.08}
\newcommand{\AblBalancedGsm}{60.0}
\newcommand{\AblBalancedCyberMetric}{94.00}
\newcommand{\AblBalancedSecQaLp}{98.18}
\newcommand{\AblBalancedSecBenchEn}{80.40}
\newcommand{\AblBalancedSecBenchZh}{93.00}
\newcommand{\AblBalancedBfcl}{81.25}
\newcommand{\AblUnfrozenBnAvgSix}{80.92}
\newcommand{\AblUnfrozenBnMmlu}{77.80}
\newcommand{\AblUnfrozenBnGpqa}{41.74}
\newcommand{\AblUnfrozenBnGsm}{64.0}
\newcommand{\AblUnfrozenBnCyberMetric}{93.60}
\newcommand{\AblUnfrozenBnSecQaLp}{98.18}
\newcommand{\AblUnfrozenBnSecBenchEn}{81.60}
\newcommand{\AblUnfrozenBnSecBenchZh}{92.60}
\newcommand{\AblUnfrozenBnBfcl}{79.37}

%% file: sections/0_abstract.tex
Key-value (KV) cache memory dominates long-context LLM inference, and looped models amplify this cost by caching separate states across recurrent passes. Independent per-layer compression ignores cross-visit redundancy and degrades sharply under tight budgets. We propose Global Amortized Latent Attention (GALA), encoding one shared global base at the first full-attention visit paired with compact, FP8 quantization-conditioned stage residuals across all visits. On a \ModelTotalParamsB{}B looped MoE backbone with all \ModelMoeTensorsFrozen{} quantized expert tensors frozen, GALA adds \GalaParamsPct{}\% bottleneck parameters (\TotalTrainParamsPct{}\% total trained) to cut full-attention FP8 KV payload $8.0\times$ to \KvGalaEight{}~KiB/tok with zero re-quantization. In a matched 390M-token pilot, GALA exceeds a $6.0\times$ loop-local variant by \PtwoGalaMinusLoopAvg{}~pp at 25\% less KV; after scaled distillation and KL-anchored post-training, it retains \GalaPtRetentionPct{}\% six-benchmark accuracy (\mbox{\GalaPtMatchDeltaSix{}~pp}), recovers \GalaPtMatchBfcl{}\% matched BFCL v3 tool calling, and matches uncompressed generation (\RouterGsm{}\% GSM8K, \RouterSecQaGen{}\% SecQA-Gen) when additionally adapting \RouterParamsPct{}\% unquantized BF16 MoE gates.

%% file: sections/1_intro.tex
\section{Introduction}
\label{sec:intro}

\begin{figure*}[t]
\centering
\includegraphics[width=\textwidth]{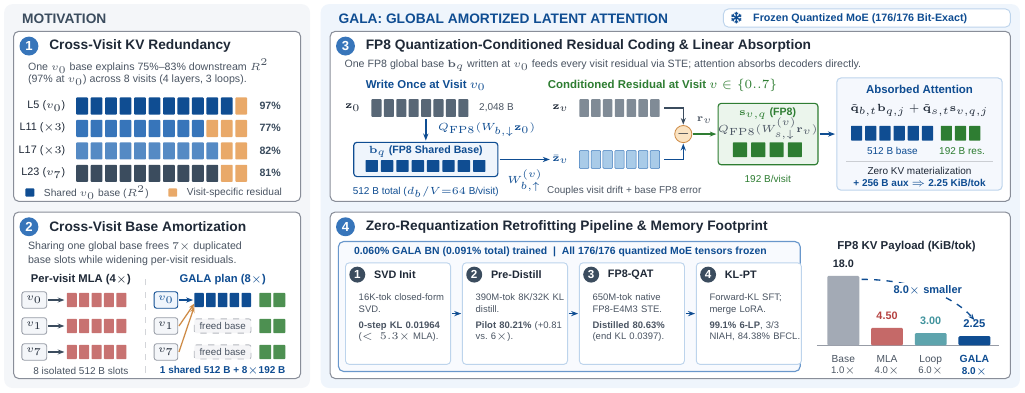}
\caption{\textbf{Overview of Global Amortized Latent Attention (GALA).} (1)~A single global base from $v_0$ explains 75\%--83\% downstream variance (97\% at $v_0$) across all eight full-attention visits. (2)~Sharing one 512~B base frees $7\times$ duplicated base slots relative to per-visit MLA. (3)~Every downstream residual encoder observes the FP8-quantized base $\mathbf{b}_q$ via STE, and attention absorbs decoders directly without KV materialization. (4)~Four-stage frozen-MoE retrofitting keeps all \ModelMoeTensorsFrozen{} quantized MoE tensors bit-exact while compressing FP8 KV payload $8.0\times$ to \KvGalaEight{}~KiB/tok.}
\label{fig:hero}
\end{figure*}

Long-context reasoning and multi-turn agentic workflows have made key-value (KV) cache capacity the primary memory bottleneck of autoregressive Transformer inference \citep{kwon2023paged,dao2024flash2}. Because cached keys and values scale linearly with sequence length and depth, KV storage reaches parity with model weights at long windows; on Inkling-2-Mini \citep{thinkingmachines2026inkling}, a 1M-token ($2^{20}$) context demands $18.0$~GiB of uncompressed FP8 KV cache, matching its \ModelArtifactGiB{}~GiB weight footprint. This pressure intensifies in looped language models \citep{dehghani2019universal,geiping2025huginn}, where shared decoder blocks execute multiple passes per token and materialize separate KV states at every visit.

Prior methods reduce KV memory along separate axes. Pretraining designs such as grouped-query attention \citep{ainslie2023gqa}, multi-head latent attention (MLA) \citep{deepseek2024v2}, and cross-layer sharing \citep{brandon2024cla,sun2024yoco} require training new checkpoints from scratch. Post-training retrofitting schemes such as MHA2MLA \citep{ji2025mha2mla}, TransMLA \citep{meng2025transmla}, and Palu \citep{chang2024palu} convert existing models into low-rank latents, but compress each layer independently. Recent looped-model schemes exploit recurrence redundancy via per-layer codecs, mixed-bit quantization, or vector quantization \citep{oneill2026lla,yang2026flashloop,zhou2026loopkv,cheong2026loopvq}, yet do not unify cross-layer and cross-loop amortization inside one linearly absorbable FP8 factorization.

We ask whether a single cross-visit factorization can achieve $8.0\times$ FP8 KV compression on a quantized mixture-of-experts (MoE) model without re-quantizing any expert tensor. Probing Inkling-2-Mini (\ModelTotalParamsB{}B total / \ModelActiveParamsB{}B active \citep{thinkingmachines2026inkling}) reveals strong cross-visit coherence: one \GalaBaseDim{}-dimensional global base from the initial full-attention visit ($v_0$) explains an average of \ProbeGalaRtwoDownMean{}\% (range \ProbeGalaRtwoDownMin{}\%--\ProbeGalaRtwoDownMax{}\%) of variance across all seven downstream visits spanning distinct physical layers and \ModelLoopPasses{} recurrent passes. Leveraging this structure, we propose Global Amortized Latent Attention (GALA), illustrated in Figure~\ref{fig:hero}. GALA writes one shared global base $\mathbf{b} \in \mathbb{R}^{d_b}$ once per token, amortizing its cost as $d_b / V$, and adds a compact stage residual $\mathbf{s}_v \in \mathbb{R}^{d_s}$ per visit.

Crucially, GALA employs quantization-conditioned residual encoding. Rather than encoding residuals against full-precision reconstructions, GALA quantizes the global base via an FP8-E4M3 straight-through estimator \citep{bengio2013ste,micikevicius2022fp8} and computes each residual against the quantized base prediction, coupling the residual branch to both semantic drift and low-bit base quantization error. To upgrade quantized MoE models without re-quantization drift, we freeze all \ModelMoeTensorsFrozen{} quantized MoE expert tensors bit-exact and train only \GalaParamsM{}M bottleneck weights (\GalaParamsPct{}\%) and \LoraParamsM{}M mergeable attention adapters (\TotalTrainParamsPct{}\%).

We evaluate GALA against the uncompressed official release and peer $4.0\times$, $5.3\times$, and $6.0\times$ latent baselines under native FP8 KV evaluation across knowledge, reasoning, mathematics, tool calling, root-cause mapping, and 32K retrieval, establishing three findings:

\begin{itemize}
\setlength{\itemsep}{1.5pt}\setlength{\parskip}{0pt}\setlength{\topsep}{2pt}
    \item Before training, $8.0\times$ GALA (\KvGalaEight{}~KiB/tok) achieves lower zero-step KL (\ProbeGalaKl{}) and worst-visit RMSE (\ProbeGalaRmseMax{}) than $5.3\times$ per-layer MLA (\ProbeMlaFiveKl{}, \ProbeMlaFiveRmseMax{}) at 33\% less KV memory.
    \item Under a matched 390M-token pilot budget in true FP8 evaluation, single-run $8.0\times$ GALA reaches \PtwoGalaPilotAvgSix{}\% six-benchmark average, outperforming an adapted $6.0\times$ loop-local variant (\PtwoLoopSixAvgSix{}\%) by \PtwoGalaMinusLoopAvg{}~pp overall and by \PtwoGalaMinusLoopGpqa{}~pp on GPQA-Main at 25\% less KV memory.
    \item Scaling GALA to \SthreeTotalTokB{}B distillation tokens (650M FP8-QAT) plus forward-KL-anchored post-training retains \GalaPtRetentionPct{}\% six-benchmark accuracy (\mbox{\GalaPtMatchDeltaSix{}~pp}), preserves \GalaFullNiah{} 32K recall, and recovers \GalaPtMatchBfcl{}\% matched BFCL v3 (vs.\ \BaseBfclAvg{}\% pretrained base). Optionally co-adapting the 24 BF16 MoE gates (\RouterParamsM{}M, \RouterParamsPct{}\%) with all \ModelMoeTensorsFrozen{} quantized experts frozen matches uncompressed generation (\RouterGsm{}\% GSM8K, \RouterSecQaGen{}\% SecQA-Gen, \RouterCtiAte{}\% CTI-ATE F1).
\end{itemize}

%% file: sections/2_related.tex
\section{Related Work}
\label{sec:related}

We position GALA across four lines of research on KV cache reduction and parameter-efficient retrofitting.

\paragraph{Intra-Layer Attention Sharing and MLA Retrofitting.}
Multi-query attention \citep{shazeer2019mqa} and grouped-query attention \citep{ainslie2023gqa} share KV heads within each layer, while DeepSeek-V2 and DeepSeek-V3 \citep{deepseek2024v2,deepseek2024v3} introduce Multi-Head Latent Attention (MLA) to compress per-layer keys and values into linearly absorbable low-rank latents. Post-training retrofitting methods convert pretrained checkpoints without pretraining from scratch: Palu \citep{chang2024palu} and Eigen Attention \citep{saxena2024eigen} apply per-layer SVD projections, MHA2MLA \citep{ji2025mha2mla} decouples low-sensitivity RoPE channels before distillation, and TransMLA \citep{meng2025transmla} uses balanced key-value PCA. Unlike intra-layer schemes, GALA amortizes one global base across all full-attention visits with compact per-visit residuals.

\paragraph{Cross-Layer and Cross-Loop KV Compression.}
Cross-Layer Attention \citep{brandon2024cla} and YOCO \citep{sun2024yoco} share KV caches across depth during pretraining, while MiniCache \citep{liu2024minicache} and xKV \citep{chang2025xkv} merge adjacent layers or align grouped singular vectors post-training. For looped Transformers \citep{dehghani2019universal,geiping2025huginn}, Looped Latent Attention (LLA) \citep{oneill2026lla} applies shared-latent per-head codecs across recurrence steps, and Hybrid Latent Attention (HLA) \citep{hla2026looped} combines exact sliding-window caches with compressed distant latents. Along the loop axis, FlashLoop \citep{yang2026flashloop} uses training-free lazy updates with closed-loop KV-residual quantization, LoopKV \citep{zhou2026loopkv} profiles per-(loop, layer) sensitivity for mixed-bit serving and cache reuse, and LoopVQ \citep{cheong2026loopvq} applies sub-1-bit cross-loop vector quantization. GALA complements loop-only quantization by coupling one global base across physical layers and recurrent passes with absorbable FP8-conditioned residuals.

\paragraph{KV Quantization, Eviction, and Sliding Windows.}
KIVI \citep{liu2024kivi} and KVQuant \citep{hooper2024kvquant} quantize caches to 2--4 bits asymmetrically, whereas FP8 \citep{micikevicius2022fp8} and microscaling formats \citep{rouhani2023mx} provide hardware-native precision. Token-eviction methods such as H$_2$O \citep{zhang2023h2o} and attention-sink windows \citep{xiao2024streamingllm,jiang2023mistral} discard older tokens, risking exact recall failures on long-context needle tasks \citep{hsieh2024ruler}. GALA retains every token and integrates FP8 straight-through quantization \citep{bengio2013ste} inside its cross-visit factorization.

\paragraph{Parameter-Efficient Retrofitting and Distillation.}
Adapting quantized sparse MoE models \citep{jiang2024mixtral,deepseek2024v3} without re-quantization loss requires freezing expert weights. GALA combines mergeable low-rank adaptation \citep{hu2022lora}, full-vocabulary knowledge distillation \citep{hinton2015distill}, and weight-space merging \citep{wortsman2022soups} into a frozen-MoE retrofitting pipeline.

%% file: sections/3_prelim.tex
\section{Preliminaries and Structural Motivation}
\label{sec:prelim}

\subsection{KV Cache Anatomy in Hybrid Looped Models}
An autoregressive Transformer with hybrid local sliding-window attention (SWA, $O(W)$ memory) and full attention ($O(T)$ memory) concentrates its long-context KV footprint inside full-attention visits. Our backbone, Inkling-2-Mini \citep{thinkingmachines2026inkling} (\ModelTotalParamsB{}B total / \ModelActiveParamsB{}B active, \ModelExpertsTotal{} experts with top-\ModelExpertsActive{} routing, 1M-token context), expands \ModelPhysLayers{} physical layers into \ModelEffLayers{} effective layers via a \ModelLoopPasses{}-pass loop over layers 6--17. Twenty layers use SWA ($W{=}1024$) and \ModelFullPhysLayers{} physical layers $\{5, 11, 17, 23\}$ use full attention ($H_q{=}\ModelQueryHeads{}$, $H_{\mathrm{kv}}{=}\ModelKVHeads{}$, $D{=}\ModelHeadDim{}$). Because layers 11 and 17 sit inside the \ModelLoopPasses{}-pass loop, each token traverses $V{=}\ModelFullVisits{}$ full-attention visits:
\begin{equation}
\label{eq:visit_order}
\mathcal{V} = \bigl(L_5^{(0)}\!, L_{11}^{(0)}\!, L_{17}^{(0)}\!, L_{11}^{(1)}\!, L_{17}^{(1)}\!, L_{11}^{(2)}\!, L_{17}^{(2)}\!, L_{23}^{(0)}\bigr),
\end{equation}
indexed by $v \in \{0, \dots, V-1\}$. At each visit, the backbone applies a short depthwise convolution and RMSNorm to projected keys and values before attention, yielding $\mathbf{z}_{v,t} = [\mathbf{k}_{v,t}; \mathbf{v}_{v,t}] \in \mathbb{R}^{d_{\mathrm{kv}}}$ with $d_{\mathrm{kv}} = 2 H_{\mathrm{kv}} D = \ModelKVFlatDim{}$. Across all $V{=}\ModelFullVisits{}$ visits plus one auxiliary multi-token prediction (MTP) full-attention head, uncompressed storage consumes \KvBaseBfSixteen{}~KiB/tok in BF16 and \KvBaseFpEight{}~KiB/tok in native FP8-E4M3 (Table~\ref{tab:arch_probe}), reaching $18.0$~GiB at $2^{20}$ (1M) tokens. The model stores \ModelMoeTensorsFrozen{} quantized MoE expert tensors (20 NVFP4 layers $\times 8$ weight/scale tensors plus 4 MXFP8 layers $\times 4$), while attention projections remain in BF16.

\begin{figure*}[t]
\centering
\includegraphics[width=\textwidth]{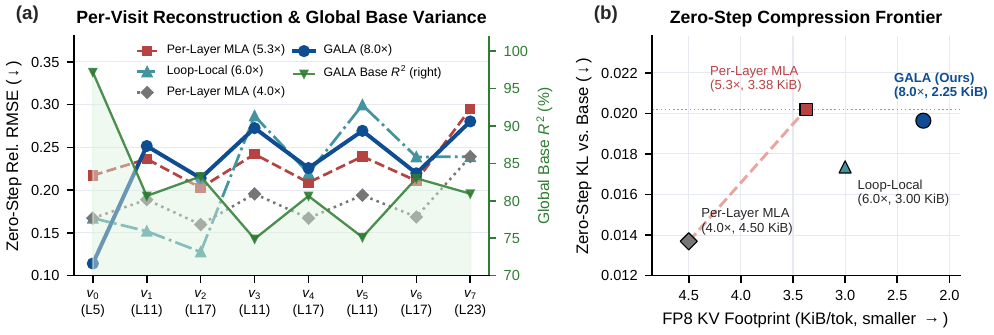}
\caption{\textbf{Zero-step cross-visit variance and compression probe (no training).} (a)~Per-visit relative RMSE across all \ModelFullVisits{} visits (left) and variance explained ($R^2$, right) by GALA's single \GalaBaseDim{}-dim global base from $v_0$ (\ProbeGalaRtwoVZero{}\% at $v_0$, \ProbeGalaRtwoDownMin{}\%--\ProbeGalaRtwoDownMax{}\%, mean \ProbeGalaRtwoDownMean{}\% across downstream $v_1$--$v_7$). (b)~Zero-step forward KL vs.\ FP8 KV payload: before training, $8.0\times$ GALA (\KvGalaEight{}~KiB/tok, KL \ProbeGalaKl{}) beats $5.3\times$ per-layer MLA (\KvMlaFive{}~KiB/tok, KL \ProbeMlaFiveKl{}).}
\label{fig:probe}
\end{figure*}

\begin{table}[t]
\centering
\caption{\textbf{KV compression architectures and zero-step SVD probe.} All candidates use SVD initialization on 16K calibration tokens and 4K held-out validation tokens (zero training). Payload ratios are relative to native FP8 (\KvBaseFpEight{}~KiB/tok).}
\label{tab:arch_probe}
\footnotesize
\setlength{\tabcolsep}{1.7pt}
\begin{tabular}{lccccc}
\toprule
Method & KV & Ratio & Param & 0-Step & Max \\
 & (KiB/t) & (FP8) & (M) & KL $\downarrow$ & RMSE $\downarrow$ \\
\midrule
Base (BF16) & \KvBaseBfSixteen{} & $0.5\times$ & 0.00 & 0.0000 & 0.000 \\
Base (FP8) & \KvBaseFpEight{} & $1.0\times$ & 0.00 & 0.0000 & 0.000 \\
MLA ($d_c{=}512$) & \KvMlaFour{} & $4.0\times$ & \MlaFourParamsM{} & \ProbeMlaFourKl{} & \ProbeMlaFourRmseMax{} \\
MLA ($d_c{=}384$) & \KvMlaFive{} & $5.3\times$ & \MlaFiveParamsM{} & \ProbeMlaFiveKl{} & \ProbeMlaFiveRmseMax{} \\
Loop ($512{+}128$) & \KvLoopSix{} & $6.0\times$ & \LoopSixParamsM{} & \ProbeLoopSixKl{} & \ProbeLoopSixRmseMax{} \\
\textbf{GALA ($512{+}192$)} & \textbf{\KvGalaEight{}} & \textbf{8.0$\times$} & \textbf{\GalaParamsM{}} & \textbf{\ProbeGalaKl{}} & \textbf{\ProbeGalaRmseMax{}} \\
\bottomrule
\end{tabular}
\end{table}

\subsection{Cross-Visit Spectral Redundancy}
Before training any weights, we collect full-attention KV activations over 16 calibration sequences ($16{,}384$ tokens), fit closed-form truncated SVD projections for four candidate factorizations, and evaluate zero-step forward KL on 4 held-out sequences ($4{,}096$ tokens): independent per-layer MLA at $4.0\times$ ($d_c{=}512$) and $5.3\times$ ($d_c{=}384$), an adapted $6.0\times$ loop-local variant ($512$-dim bases per physical layer plus $128$-dim loop deltas), and GALA at $8.0\times$ (one $512$-dim global base from $v_0$ plus $192$-dim stage residuals).

Figure~\ref{fig:probe} and Table~\ref{tab:arch_probe} reveal two structural insights. First, full-attention KV states exhibit strong cross-visit coupling: the single global base $\mathbf{b} \in \mathbb{R}^{512}$ from layer~5 ($v_0$, \ProbeGalaRtwoVZero{}\% $R^2$) explains an average of \ProbeGalaRtwoDownMean{}\% (range \ProbeGalaRtwoDownMin{}\%--\ProbeGalaRtwoDownMax{}\%) of KV energy across all seven downstream visits $v_1$--$v_7$, including post-loop layer~23 ($v_7$, \ProbeGalaRtwoVSeven{}\%). Second, shrinking independent per-layer MLA from $d_c{=}512$ ($4.0\times$) to $d_c{=}384$ ($5.3\times$) raises zero-step KL from \ProbeMlaFourKl{} to \ProbeMlaFiveKl{} and drives worst-visit RMSE to \ProbeMlaFiveRmseMax{}. Although $5.3\times$ MLA keeps slightly lower downstream $v_1$--$v_7$ mean RMSE (\ProbeMlaFiveRmseDownMean{} vs.\ \ProbeGalaRmseDownMean{}, Appendix Table~\ref{tab:app_probe_full}), GALA's strong $v_0$ fidelity (\ProbeGalaRmseVZero{}) and bounded worst-visit error (\ProbeGalaRmseMax{}) yield lower zero-step KL (\ProbeGalaKl{}) at 33\% less KV memory, using \GalaParamsM{}M projection parameters (below $4.0\times$ MLA's \MlaFourParamsM{}M, above $5.3\times$ MLA's \MlaFiveParamsM{}M).

%% file: sections/4_method.tex
\section{GALA: Global Amortized Latent Attention}
\label{sec:method}

We now formalize Global Amortized Latent Attention (GALA), its FP8 quantization-conditioned residual coding, its linear absorption equivalence, and our zero-requantization frozen-MoE training procedure. Formal error bounds, decoding complexity analysis, and proofs appear in Appendix~\ref{app:theory}.

\subsection{Global Base Amortization and Residual Factorization}
For each token $t$, let $\mathbf{z}_{v,t} = [\mathbf{k}_{v,t}; \mathbf{v}_{v,t}] \in \mathbb{R}^{d_{\mathrm{kv}}}$ denote the concatenated key-value representation at full-attention visit $v \in \{0, \dots, V-1\}$. GALA parameterizes the entire $V$-visit KV trajectory using \GalaMatrices{} lightweight linear projections: one shared global encoder $W_{b,\downarrow} \in \mathbb{R}^{d_b \times d_{\mathrm{kv}}}$, $V$ visit-specific base decoders $\{W_{b,\uparrow}^{(v)} \in \mathbb{R}^{d_{\mathrm{kv}} \times d_b}\}_{v=0}^{V-1}$, and $V$ pairs of compact stage residual encoders and decoders $\{W_{s,\downarrow}^{(v)} \in \mathbb{R}^{d_s \times d_{\mathrm{kv}}},\, W_{s,\uparrow}^{(v)} \in \mathbb{R}^{d_{\mathrm{kv}} \times d_s}\}_{v=0}^{V-1}$.

At the initial full-attention visit $v=0$, GALA projects $\mathbf{z}_{0,t}$ into a single shared global latent base and immediately quantizes it to native FP8-E4M3:
\begin{equation}
\label{eq:global_base}
\mathbf{b}_t = W_{b,\downarrow}\,\mathbf{z}_{0,t} \in \mathbb{R}^{d_b}, \qquad
\mathbf{b}_{q,t} = Q_{\mathrm{FP8}}(\mathbf{b}_t),
\end{equation}
where $Q_{\mathrm{FP8}}(\cdot)$ denotes per-token symmetric FP8-E4M3 quantization with dynamic scale $\alpha_t = \max(\|\mathbf{x}_t\|_\infty, 10^{-6}) / 448$ and straight-through gradient estimation \citep{bengio2013ste}:
\begin{equation}
\label{eq:fp8_ste}
\begin{aligned}
Q_{\mathrm{FP8}}(\mathbf{x}) &= \mathbf{x} + \mathrm{sg}\bigl(\tilde{\mathbf{x}} - \mathbf{x}\bigr), \\
\tilde{\mathbf{x}} &= \alpha\,\mathrm{cast}_{\mathrm{E4M3}}\!\left(\mathrm{clip}(\mathbf{x}/\alpha, -448, 448)\right),
\end{aligned}
\end{equation}
with $\mathrm{sg}(\cdot)$ denoting the stop-gradient operator.

At every visit $v \in \{0, \dots, V-1\}$, GALA decodes a visit-specific base prediction $\bar{\mathbf{z}}_{v,t} = W_{b,\uparrow}^{(v)} \mathbf{b}_{q,t}$ directly from the \emph{quantized} global base, computes the discrepancy against the exact KV state, and compresses that residual into a compact quantized stage latent:
\begin{align}
\label{eq:residual_code}
\mathbf{r}_{v,t} &= \mathbf{z}_{v,t} - W_{b,\uparrow}^{(v)}\,\mathbf{b}_{q,t}, \\
\mathbf{s}_{v,q,t} &= Q_{\mathrm{FP8}}\!\left(W_{s,\downarrow}^{(v)}\,\mathbf{r}_{v,t}\right) \in \mathbb{R}^{d_s}, \\
\label{eq:reconstruct}
\hat{\mathbf{z}}_{v,t} &= W_{b,\uparrow}^{(v)}\,\mathbf{b}_{q,t} + W_{s,\uparrow}^{(v)}\,\mathbf{s}_{v,q,t}.
\end{align}
Splitting $\hat{\mathbf{z}}_{v,t} = [\hat{\mathbf{k}}_{v,t}; \hat{\mathbf{v}}_{v,t}]$ recovers the reconstructed keys and values for visit $v$.

\paragraph{Quantization-Conditioned Residual Formulation.}
Decomposing $\mathbf{b}_{q,t} = \mathbf{b}_t - \boldsymbol{\delta}_{b,t}$, where $\boldsymbol{\delta}_{b,t}$ is the FP8 quantization noise of the shared base, Equation~\eqref{eq:residual_code} expands to $\mathbf{r}_{v,t} = (\mathbf{z}_{v,t} - W_{b,\uparrow}^{(v)}\mathbf{b}_t) + W_{b,\uparrow}^{(v)}\boldsymbol{\delta}_{b,t}$. Because $W_{s,\downarrow}^{(v)}$ observes this exact post-quantization discrepancy during both QAT training and inference, the stage latent $\mathbf{s}_{v,q,t}$ is coupled to both visit-specific semantic refinement and the component of base quantization noise lying in $\mathrm{col}(W_{s,\uparrow}^{(v)})$ (Proposition~\ref{prop:fp8_absorb} in Appendix~\ref{app:theory}).

\paragraph{Memory Amortization and Subspace Structure.}
Storing $\mathbf{b}_{q,t}$ once and $\{\mathbf{s}_{v,q,t}\}_{v=0}^{V-1}$ per visit yields a main-model FP8 payload of $d_b + V d_s$ bytes/token ($d_b/V + d_s$ amortized/visit); an independent $256$-dim FP8 projection compresses the auxiliary MTP head. With $d_b{=}\GalaBaseDim{}$, $d_s{=}\GalaStageDim{}$, and $V{=}\ModelFullVisits{}$, GALA stores $512 + 8{\times}192 + 256 = 2{,}304$~B/tok $= \KvGalaEight{}$~KiB/tok ($8.0\times$ nominal reduction vs.\ FP8 at \KvBaseFpEight{}~KiB/tok and $16.0\times$ vs.\ BF16; FP16 per-token dynamic scales add $\approx 18$~B/tok, $<0.8\%$). Each visit reconstructs within $\mathrm{col}(W_{b,\uparrow}^{(v)}) + \mathrm{col}(W_{s,\uparrow}^{(v)})$ (up to $d_b+d_s=\GalaEffDim{}$ dims), where the $512$-dim base is fixed at $v_0$ and the $192$-dim residual carries visit-specific innovation at $256$~B/visit amortized.

\paragraph{Exact Linear Absorption.}
Let $W_{b,\uparrow}^{(v)} = [W_{b,K}^{(v)}; W_{b,V}^{(v)}]$ and $W_{s,\uparrow}^{(v)} = [W_{s,K}^{(v)}; W_{s,V}^{(v)}]$ denote the key and value blocks of the visit-$v$ decoders. For architectures with position-independent key-value projections (such as learned relative-bias attention or decoupled RoPE), the attention logit between query $\mathbf{q}_{v,t}$ and cached token $j$ factorizes exactly without materializing $\hat{\mathbf{k}}_{v,j}$:
\begin{equation}
\label{eq:absorb}
\mathbf{q}_{v,t}^\top \hat{\mathbf{k}}_{v,j}
= \underbrace{\bigl(\mathbf{q}_{v,t}^\top W_{b,K}^{(v)}\bigr)}_{\tilde{\mathbf{q}}_{b,t}} \mathbf{b}_{q,j}
+ \underbrace{\bigl(\mathbf{q}_{v,t}^\top W_{s,K}^{(v)}\bigr)}_{\tilde{\mathbf{q}}_{s,t}} \mathbf{s}_{v,q,j},
\end{equation}
and value aggregation similarly absorbs $[W_{b,V}^{(v)},\, W_{s,V}^{(v)}]$ after softmax weighting (Proposition~\ref{prop:absorb}, including compute-vs-bandwidth complexity analysis in Appendix~\ref{app:theory}).

\subsection{Zero-Requantization Frozen-MoE Retrofitting}
Production MoE models are routinely distributed in low-bit formats such as NVFP4 and MXFP8 \citep{rouhani2023mx}. Updating MoE expert weights during KV compression forces full dequantization and re-quantization across billions of parameters, risking compounding quantization drift. GALA avoids re-quantization by construction:

\begin{algorithm}[t]
\caption{GALA Forward and Checkpoint-Safe Training}
\label{alg:gala}
\begin{algorithmic}[1]
\REQUIRE KV states $\{\mathbf{z}_{v}\}_{v=0}^{V-1}$, projections $(W_{b,\downarrow}, \{W_{b,\uparrow}^{(v)}, W_{s,\downarrow}^{(v)}, W_{s,\uparrow}^{(v)}\})$, quantization operator $Q$ ($Q_{\mathrm{FP8}}$ if QAT, else identity).
\STATE Reset buffers $\mathbf{z}_0^{\mathrm{buf}} \leftarrow \emptyset$, $\mathbf{b}_q^{\mathrm{buf}} \leftarrow \emptyset$.
\FOR{$v = 0, \dots, V-1$}
    \IF{$v = 0$}
        \STATE $\mathbf{z}_0^{\mathrm{buf}} \leftarrow \mathrm{sg}(\mathbf{z}_0)$
        \STATE $\mathbf{b}_q \leftarrow Q(W_{b,\downarrow}\,\mathbf{z}_0)$;\quad $\mathbf{b}_q^{\mathrm{buf}} \leftarrow \mathrm{sg}(\mathbf{b}_q)$
    \ELSE
        \STATE $\mathbf{b}_q \leftarrow Q(W_{b,\downarrow}\,\mathbf{z}_0^{\mathrm{buf}})$ if training else $\mathbf{b}_q^{\mathrm{buf}}$
    \ENDIF
    \STATE $\bar{\mathbf{z}}_v \leftarrow W_{b,\uparrow}^{(v)}\,\mathbf{b}_q$;\quad $\mathbf{r}_v \leftarrow \mathbf{z}_v - \bar{\mathbf{z}}_v$
    \STATE $\mathbf{s}_{v,q} \leftarrow Q(W_{s,\downarrow}^{(v)}\,\mathbf{r}_v)$;\quad $\hat{\mathbf{z}}_v \leftarrow \bar{\mathbf{z}}_v + W_{s,\uparrow}^{(v)}\,\mathbf{s}_{v,q}$
\ENDFOR
\STATE \textbf{return} Reconstructed states $\{\hat{\mathbf{z}}_v\}_{v=0}^{V-1}$ and $(\mathbf{b}_q, \{\mathbf{s}_{v,q}\})$.
\end{algorithmic}
\end{algorithm}

\begin{enumerate}
\setlength{\itemsep}{2pt}\setlength{\parskip}{0pt}\setlength{\topsep}{3pt}
    \item \textbf{Frozen Quantized Experts with Mergeable Adapters.} All \ModelMoeTensorsFrozen{} quantized MoE expert tensors remain strictly frozen throughout training. Only the \GalaMatrices{} BF16 GALA projections (\GalaParamsM{}M parameters, \GalaParamsPct{}\%) and rank-32 LoRA adapters (\LoraParamsM{}M) on the \LoraMergedLayers{} unquantized BF16 attention projections are trained (\TotalTrainParamsM{}M, \TotalTrainParamsPct{}\%) \citep{hu2022lora}; optionally, the 24 unquantized BF16 MoE routing gates (\RouterParamsM{}M, \RouterParamsPct{}\%) can also be co-adapted during post-training without touching any quantized expert weight. At export, LoRA deltas fold losslessly into BF16 attention weights, keeping all \ModelMoeTensorsFrozen{} MoE tensors bit-exact (verified by checksum).
    \item \textbf{Checkpoint-Safe Cross-Visit Backpropagation.} Under activation checkpointing across decoder blocks, passing $\mathbf{b}_q$ directly from layer~5 to later visits breaks checkpoint boundaries or detaches gradients from $W_{b,\downarrow}$. As shown in Algorithm~\ref{alg:gala}, GALA caches the detached layer-5 KV input $\mathbf{z}_0^{\mathrm{buf}} = \mathrm{sg}(\mathbf{z}_0)$ and recomputes $Q_{\mathrm{FP8}}(W_{b,\downarrow}\mathbf{z}_0^{\mathrm{buf}})$ inside each downstream checkpointed visit. Thus $W_{b,\downarrow}$ receives exact aggregated gradients from all $V$ visits at negligible cost ($O(d_b d_{\mathrm{kv}})$ per token).
    \item \textbf{Multi-Stage Distillation and Forward-KL-Anchored Post-Training.} Starting from SVD initialization, we train progressively: (i)~390M-token BF16 pre-distillation (150M KV-MSE warmup, 200M 8K and 40M 32K chunked full-vocabulary forward KL, FP8-STE off); (ii)~650M-token native FP8-E4M3 STE distillation at 8K (500M) and 32K (150M) (\SthreeTotalTokB{}B total); and (iii)~multi-domain post-training combining cross-entropy with a forward KL anchor to the base model, optionally followed by weight-space merging \citep{wortsman2022soups}.
\end{enumerate}

%% file: sections/5_experiments.tex
\section{Experiments}
\label{sec:experiments}

We evaluate GALA across general knowledge, graduate reasoning, mathematics, tool calling, specialist technical QA, generative root-cause mapping, and 32K needle retrieval, comparing directly against the uncompressed official release and peer latent compression architectures under native FP8 KV evaluation.

\subsection{Experimental Setup}
\label{sec:setup}

\paragraph{Backbone and Baselines.}
All experiments use Inkling-2-Mini \citep{thinkingmachines2026inkling} (\ModelTotalParamsB{}B total / \ModelActiveParamsB{}B active parameters, \ModelPhysLayers{} physical / \ModelEffLayers{} effective layers via a \ModelLoopPasses{}-pass loop, \ModelExpertsTotal{} experts with top-\ModelExpertsActive{} routing, and $V{=}\ModelFullVisits{}$ full-attention visits). Every compressed variant freezes all \ModelMoeTensorsFrozen{} quantized MoE tensors and trains only bottleneck projections plus mergeable rank-32 LoRA adapters on the \LoraMergedLayers{} unquantized BF16 attention projections. Under matched native FP8-E4M3 KV evaluation, we compare: (i)~\textbf{Base ($1.0\times$)}, the official uncompressed release (\KvBaseFpEight{}~KiB/tok FP8, \KvBaseBfSixteen{}~KiB/tok BF16); (ii)~\textbf{Per-Layer MLA ($4.0\times$, $d_c{=}512$)}, independent per-visit SVD-initialized MLA bottlenecks (\KvMlaFour{}~KiB/tok, \MlaFourParamsM{}M params) \citep{deepseek2024v2,ji2025mha2mla,meng2025transmla}, alongside \textbf{MLA ($5.3\times$, $d_c{=}384$)} in the zero-step probe; (iii)~\textbf{Loop-Local ($6.0\times$, $512{+}128$)}, an adapted cross-loop residual variant inspired by LLA \citep{oneill2026lla} with separate $512$-dim bases per physical layer plus $128$-dim loop deltas (\KvLoopSix{}~KiB/tok, \LoopSixParamsM{}M params); and (iv)~\textbf{GALA ($8.0\times$, $512{+}192$)}, one shared \GalaBaseDim{}-dim global base plus \GalaStageDim{}-dim FP8-conditioned stage residuals (\KvGalaEight{}~KiB/tok, \GalaParamsM{}M params).

\begin{table}[t]
\centering
\caption{\textbf{Evaluation benchmark inventory.} Matched splits compare all architectures identically; extended splits evaluate final GALA ($8.0\times$) at larger scale (BFCL $n{=}400$ spans 4 categories $\times 100$ items).}
\label{tab:benchmarks}
\scriptsize
\setlength{\tabcolsep}{2.0pt}
\begin{tabular}{llcc}
\toprule
Benchmark & Protocol & Match & Full \\
\midrule
MMLU \citep{hendrycks2021mmlu} & General MCQ (LP) & 500 & 500 \\
GPQA-Main \citep{rein2024gpqa} & Grad.\ Science (LP) & 448 & 448 \\
GSM8K \citep{cobbe2021gsm8k} & Math (Gen) & 50 & 50 \\
BFCL v3 \citep{patil2025bfcl} & Tool Call (AST) & 160 & 400 \\
NIAH-32K \citep{hsieh2024ruler} & 32K Recall (3 depths) & 3 & 3 \\
CyberMetric \citep{tihanyi2024cybermetric} & Tech.\ QA (LP) & 500 & 500 \\
CTI-RCM \citep{alam2024ctibench} & Root Cause (Gen) & 200 & 200 \\
CTI-ATE \citep{alam2024ctibench} & Tech.\ Extract (F1) & 60 & 60 \\
SecQA v2 \citep{liu2023secqa} & Tech.\ QA (LP / Gen) & 110 / 50 & 110 / 110 \\
SecBench-EN \citep{jing2024secbench} & Tech.\ MCQ (LP) & 500 & 607 \\
SecBench-ZH \citep{jing2024secbench} & Multiling.\ (LP) & 500 & 2,393 \\
\bottomrule
\end{tabular}
\end{table}

\begin{figure*}[t]
\centering
\includegraphics[width=\textwidth]{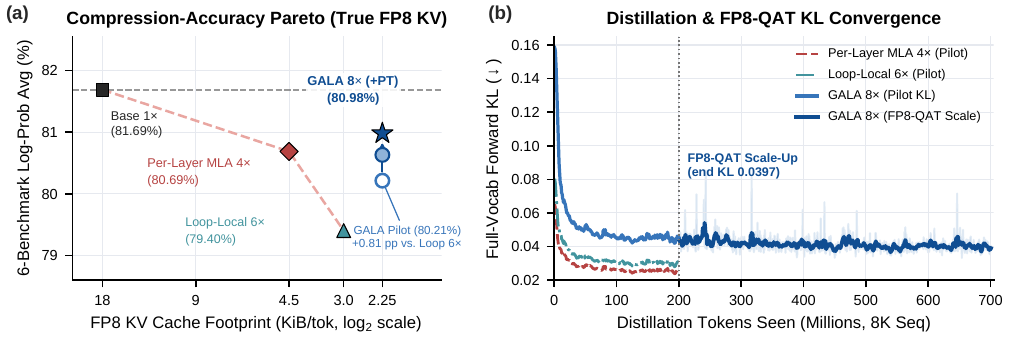}
\caption{\textbf{Compression-accuracy Pareto frontier and distillation convergence (True FP8 KV).} (a)~Six-benchmark log-probability average vs.\ FP8 KV payload ($\log_2$ scale). Under an identical 390M-token pilot (single run), GALA ($8.0\times$, \KvGalaEight{}~KiB/tok) reaches \PtwoGalaPilotAvgSix{}\% vs.\ \PtwoLoopSixAvgSix{}\% for Loop-Local ($6.0\times$, \PtwoGalaMinusLoopAvg{}~pp at 25\% less KV). Scaling to \SthreeTotalTokB{}B distillation (650M FP8-QAT) and KL-anchored post-training lifts GALA to \GalaPtMatchAvgSix{}\% (\GalaPtMatchDeltaSix{}~pp vs.\ Base). (b)~Full-vocabulary forward KL across 200M pilot and 500M 8K FP8-QAT scale-up (end KL \SthreeKlEnd{}).}
\label{fig:pareto}
\end{figure*}

\paragraph{Training Budgets and Evaluation Protocol.}
In our controlled pilot comparison, Per-Layer MLA ($4.0\times$), Loop-Local ($6.0\times$), and GALA ($8.0\times$) receive the exact same 390M-token single-run curriculum (FP8-STE off during pilot training) across diverse multi-domain corpora spanning general web text, mathematics, software code, technical documentation, and structured dialogue: 150.4M tokens of 8K KV-MSE warmup, 200.5M tokens of 8K full-vocabulary forward KL distillation, and 40.1M tokens of 32K long-context adaptation. We then scale GALA with 500.2M 8K and 150.2M 32K native FP8-STE QAT distillation tokens (\SthreeTotalTokB{}B cumulative tokens), followed by lightweight forward-KL-anchored post-training on decontaminated multi-domain instruction, reasoning, and tool-use trajectories (strict 13-gram and exact-ID filtering removes any overlap with all evaluation sets). Complete hyperparameters and loss weights appear in Appendix~\ref{app:protocol}. Table~\ref{tab:benchmarks} summarizes all eleven evaluation benchmarks. Every compressed checkpoint is evaluated with native per-token FP8-E4M3 quantization active on all cached latents.

\subsection{Main Comparison}
\label{sec:main_results}

\begin{table*}[t]
\centering
\caption{\textbf{Main benchmark comparison under native FP8 KV evaluation.} All models use identical matched splits (Table~\ref{tab:benchmarks}; SecQA-Gen $n{=}50$, GSM8K $n{=}50$). ``6-LP Avg'' averages the six deterministic LP benchmarks; $\Delta$ is change vs.\ Base ($1.0\times$). Bold marks best $6\times$--$8\times$ score(s) (including ties); underlined entries exceed $4.0\times$ MLA (Distilled/Final use additional compute beyond the 390M pilot).}
\label{tab:main_results}
\footnotesize
\setlength{\tabcolsep}{2.3pt}
\begin{tabular}{lccccccccccccc}
\toprule
Method & KV & Ratio & 6-LP & $\Delta$ & MMLU & GPQA & Cyber & SecQA & SecB & SecB & SecQA & GSM8K & NIAH \\
 & (KiB/t) & (FP8) & Avg & (pp) & (LP) & Main & Metric & (LP) & EN & ZH & (Gen) & ($n{=}50$) & 32K \\
\midrule
Base (Uncompressed) & \KvBaseFpEight{} & $1.0\times$ & \PtwoBaseAvgSix{} & \PtwoBaseDeltaSix{} & \PtwoBaseMmlu{} & \PtwoBaseGpqa{} & \PtwoBaseCyberMetric{} & \PtwoBaseSecQaLp{} & \PtwoBaseSecBenchEn{} & \PtwoBaseSecBenchZh{} & \PtwoBaseSecQaGen{} & \PtwoBaseGsm{} & \PtwoBaseNiah{} \\
\midrule
\multicolumn{14}{l}{\textit{Matched 390M-Token Pilot Comparison (True FP8 KV Evaluation, Single Run)}} \\
Per-Layer MLA ($d_c{=}512$) & \KvMlaFour{} & $4.0\times$ & \PtwoMlaFourAvgSix{} & \PtwoMlaFourDeltaSix{} & \PtwoMlaFourMmlu{} & \PtwoMlaFourGpqa{} & \PtwoMlaFourCyberMetric{} & \PtwoMlaFourSecQaLp{} & \PtwoMlaFourSecBenchEn{} & \PtwoMlaFourSecBenchZh{} & \PtwoMlaFourSecQaGen{} & \PtwoMlaFourGsm{} & \PtwoMlaFourNiah{} \\
Loop-Local ($512{+}128$) & \KvLoopSix{} & $6.0\times$ & \PtwoLoopSixAvgSix{} & \PtwoLoopSixDeltaSix{} & \PtwoLoopSixMmlu{} & \PtwoLoopSixGpqa{} & \PtwoLoopSixCyberMetric{} & \textbf{\PtwoLoopSixSecQaLp{}} & \PtwoLoopSixSecBenchEn{} & \underline{\PtwoLoopSixSecBenchZh{}} & \PtwoLoopSixSecQaGen{} & \PtwoLoopSixGsm{} & \textbf{\PtwoLoopSixNiah{}} \\
\textbf{GALA Pilot ($512{+}192$)} & \textbf{\KvGalaEight{}} & \textbf{8.0$\times$} & \PtwoGalaPilotAvgSix{} & \PtwoGalaPilotDeltaSix{} & \PtwoGalaPilotMmlu{} & \PtwoGalaPilotGpqa{} & \PtwoGalaPilotCyberMetric{} & \textbf{\PtwoGalaPilotSecQaLp{}} & \PtwoGalaPilotSecBenchEn{} & \underline{\PtwoGalaPilotSecBenchZh{}} & \PtwoGalaPilotSecQaGen{} & \PtwoGalaPilotGsm{} & \textbf{\PtwoGalaPilotNiah{}} \\
\midrule
\multicolumn{14}{l}{\textit{Scaled Distillation (\SthreeTotalTokB{}B Tokens, 650M FP8-QAT) and KL-Anchored Post-Training (True FP8 KV Evaluation)}} \\
GALA Distilled ($512{+}192$) & \KvGalaEight{} & $8.0\times$ & \SthreeAvgSix{} & \SthreeDeltaSix{} & \SthreeMmlu{} & \underline{\textbf{\SthreeGpqa{}}} & \SthreeCyberMetric{} & \textbf{\SthreeSecQaLp{}} & \SthreeSecBenchEn{} & \underline{\SthreeSecBenchZh{}} & \SthreeSecQaGen{} & \SthreeGsm{} & \textbf{\SthreeNiah{}} \\
\textbf{GALA Final ($512{+}192$)} & \textbf{\KvGalaEight{}} & \textbf{8.0$\times$} & \underline{\textbf{\GalaPtMatchAvgSix{}}} & \textbf{\GalaPtMatchDeltaSix{}} & \GalaPtMatchMmlu{} & \underline{\textbf{\GalaPtMatchGpqa{}}} & \underline{\textbf{\GalaPtMatchCyberMetric{}}} & \GalaPtMatchSecQaLp{} & \underline{\GalaPtMatchSecBenchEn{}} & \underline{\textbf{\GalaPtMatchSecBenchZh{}}} & \GalaPtMatchSecQaGen{} & \GalaPtMatchGsm{} & \textbf{\GalaFullNiah{}} \\
\textbf{GALA + BF16 Router} & \textbf{\KvGalaEight{}} & \textbf{8.0$\times$} & \RouterAvgSix{} & \RouterDeltaSix{} & \textbf{\RouterMmlu{}} & \RouterGpqa{} & \RouterCyberMetric{} & \RouterSecQaLp{} & \underline{\textbf{\RouterSecBenchEn{}}} & \RouterSecBenchZh{} & \underline{\textbf{\RouterSecQaGen{}}} & \underline{\textbf{\RouterGsm{}}} & \textbf{\RouterNiah{}} \\
\bottomrule
\end{tabular}
\end{table*}

\begin{figure*}[t]
\centering
\includegraphics[width=0.96\textwidth]{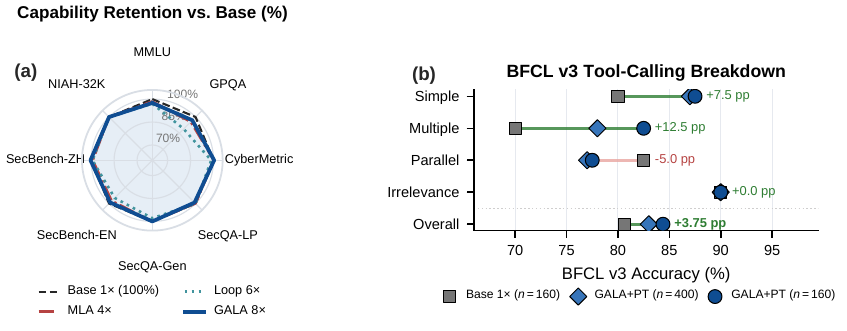}
\caption{\textbf{Capability retention and BFCL v3 tool-calling breakdown.} (a)~Relative retention (\% of Base $1.0\times$) across all eight non-math tasks in Table~\ref{tab:main_results} (six LP benchmarks, SecQA-Gen, and NIAH-32K; GSM8K is reported in Table~\ref{tab:main_results}) on a radial range of 60\%--106\% (GALA retains 97.0\%--100.4\%). (b)~BFCL v3 comparing pretrained Base ($n{=}160$) vs.\ post-trained GALA ($n{=}160$ and $n{=}400$): post-training recovers \GalaPtMatchBfcl{}\% matched (\GalaFullBfcl{}\% on $4\times 100$), gaining on Simple/Multiple with $-5.0$~pp on Parallel.}
\label{fig:radar_bfcl}
\end{figure*}

Figure~\ref{fig:pareto} and Table~\ref{tab:main_results} report our main compression-accuracy results under true FP8 KV evaluation.

\paragraph{Matched-Compute 390M Pilot Comparison.}
Under the identical 390M-token pilot curriculum (single run), $4.0\times$ Per-Layer MLA (\KvMlaFour{}~KiB/tok) attains \PtwoMlaFourAvgSix{}\% six-benchmark average (\PtwoMlaFourDeltaSix{}~pp vs.\ Base \PtwoBaseAvgSix{}\%), whereas $6.0\times$ Loop-Local (\KvLoopSix{}~KiB/tok) drops to \PtwoLoopSixAvgSix{}\% (\PtwoLoopSixDeltaSix{}~pp, including a $-4.91$~pp drop on GPQA-Main). At $8.0\times$ compression (\KvGalaEight{}~KiB/tok, 25\% less KV than Loop-Local and equal \GalaParamsM{}M projection parameters), GALA Pilot reaches \PtwoGalaPilotAvgSix{}\% (\PtwoGalaPilotDeltaSix{}~pp vs.\ Base), outperforming Loop-Local by \PtwoGalaMinusLoopAvg{}~pp on six-benchmark average and by \PtwoGalaMinusLoopGpqa{}~pp on GPQA-Main (\PtwoGalaPilotGpqa{}\% vs.\ \PtwoLoopSixGpqa{}\%). Interestingly, Loop-Local achieves slightly lower zero-step KL (\ProbeLoopSixKl{} vs.\ \ProbeGalaKl{}) and lower full-precision pilot training KL (Figure~\ref{fig:pareto}b), yet trails GALA under true FP8 downstream evaluation. While single-run finite-sample noise ($\approx 0.6$~pp SE on 6-LP) prevents ruling out run variance without multi-seed repeats, a plausible hypothesis is that amortizing one global base frees $50\%$ wider stage residuals ($d_s{=}192$ vs.\ $128$) that preserve higher dynamic range under per-token FP8 quantization.

\paragraph{Scaling FP8-QAT Distillation and Post-Training.}
Continuing GALA through 650M additional 8K and 32K FP8-QAT distillation tokens (\SthreeTotalTokB{}B cumulative, ending 8K KL \SthreeKlEnd{}, Figure~\ref{fig:pareto}b) improves six-benchmark average from \PtwoGalaPilotAvgSix{}\% to \SthreeAvgSix{}\% (\SthreeDeltaSix{}~pp vs.\ Base) and lifts GPQA-Main to \SthreeGpqa{}\%. Adding lightweight forward-KL-anchored post-training brings GALA Final to \GalaPtMatchAvgSix{}\% (\GalaPtMatchDeltaSix{}~pp vs.\ Base, \GalaPtRetentionPct{}\% relative retention across all six LP tasks; Figure~\ref{fig:radar_bfcl}a), with CyberMetric (\GalaPtMatchCyberMetric{}\%) and SecBench-ZH (\GalaPtMatchSecBenchZh{}\%) slightly exceeding Base. On extended full splits, GALA Final attains \GalaFullSecQaGen{}\% strict generative accuracy on full SecQA v2 ($n{=}110$) and \GalaFullSecBenchEn{}\% on full SecBench-EN ($n{=}607$). On the 50-item generative GSM8K probe ($\pm 2$~pp/item), all compressed pilot models score 66.0\%--68.0\% vs.\ Base \PtwoBaseGsm{}\%, while post-trained GALA Final scores \GalaPtMatchGsm{}\% and weight-space merging reaches \AblSoupGsm{}\% (Section~\ref{sec:ablations}).

\paragraph{Long-Context Recall and Post-Training Plasticity.}
Every GALA checkpoint achieves \GalaFullNiah{} exact retrieval on NIAH-32K across 10\%, 50\%, and 90\% context depths under native FP8 latents (matching all baselines on this 3-probe sanity check). Table~\ref{tab:bfcl_gen} and Figure~\ref{fig:radar_bfcl}b examine structured generation and tool calling. Pure next-token KL distillation noticeably degrades strict function-calling formatting (BFCL v3 \SthreeBfcl{}\%). However, GALA's $8.0\times$ compressed latent space retains strong post-training plasticity: lightweight KL-anchored post-training recovers BFCL v3 to \GalaPtMatchBfcl{}\% on the matched $n{=}160$ split (vs.\ \BaseBfclAvg{}\% for the pretrained base model, $+7.5$~pp on Simple, $+12.5$~pp on Multiple, $0.0$~pp on Irrelevance, and $-5.0$~pp on Parallel) and \GalaFullBfcl{}\% across the extended $4\times 100$ split, while lifting generative CTI root-cause mapping ($n{=}200$) from \BaseCtiRcm{}\% to \GalaCtiRcm{}\%. Because the pretrained base model did not undergo the same post-training trajectories, these gains above Base reflect preserved fine-tuning plasticity under $8.0\times$ compression rather than an intrinsic accuracy gain from compression itself.

\subsection{Design Ablations and Frozen-MoE Integrity}
\label{sec:ablations}

\begin{table}[t]
\centering
\caption{\textbf{BFCL v3 tool-calling and generative evaluation (True FP8 KV).} Matched BFCL uses $n{=}160$ (40/cat); extended uses $n{=}400$ (100/cat). CTI-RCM ($n{=}200$) and CTI-ATE ($n{=}60$, F1\%) evaluate open-ended generation. Pretrained Base did not receive post-training.}
\label{tab:bfcl_gen}
\scriptsize
\setlength{\tabcolsep}{1.7pt}
\begin{tabular}{lccccccc}
\toprule
Model & Simp. & Mult. & Para. & Irrel. & BFCL & RCM & ATE \\
 & (\%) & (\%) & (\%) & (\%) & Avg & (\%) & (F1) \\
\midrule
Base $1\times$ ($160$) & \BaseBfclSimple{} & \BaseBfclMult{} & \textbf{\BaseBfclPar{}} & \textbf{\BaseBfclIrrel{}} & \BaseBfclAvg{} & \BaseCtiRcm{} & \BaseCtiAte{} \\
GALA Dist. & \SthreeBfclSimple{} & \SthreeBfclMult{} & \SthreeBfclPar{} & \textbf{\SthreeBfclIrrel{}} & \SthreeBfcl{} & -- & -- \\
GALA Final ($160$) & \textbf{\GalaPtMatchBfclSimple{}} & \textbf{\GalaPtMatchBfclMult{}} & \GalaPtMatchBfclPar{} & \textbf{\GalaPtMatchBfclIrrel{}} & \textbf{\GalaPtMatchBfcl{}} & \textbf{\GalaCtiRcm{}} & \GalaCtiAte{} \\
GALA Final ($400$) & \GalaFullBfclSimple{} & \GalaFullBfclMult{} & \GalaFullBfclPar{} & \textbf{\GalaFullBfclIrrel{}} & \GalaFullBfcl{} & \textbf{\GalaCtiRcm{}} & \GalaCtiAte{} \\
GALA+Router$^\dagger$ & \RouterBfclSimple{} & \RouterBfclMult{} & \RouterBfclPar{} & \RouterBfclIrrel{} & \RouterBfcl{} & \RouterCtiRcm{} & \textbf{\RouterCtiAte{}} \\
\bottomrule
\end{tabular}
\par\vspace{1.5pt}
{\scriptsize $^\dagger$Matched $n{=}160$; paired Base run scores \RouterBaseCtiRcm{}\% RCM and \RouterBaseCtiAte{}\% ATE F1.}
\end{table}

\begin{figure}[t]
\centering
\includegraphics[width=0.98\columnwidth]{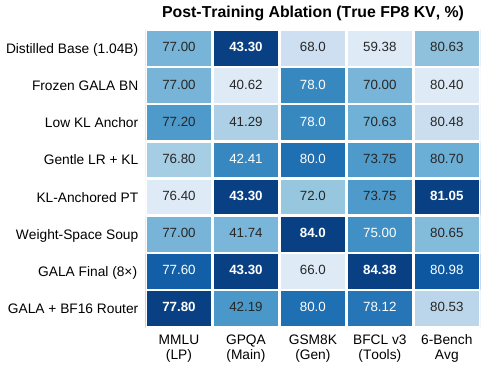}
\caption{\textbf{Post-training ablation matrix (True FP8 KV).} All rows start from the identical \SthreeTotalTokB{}B distilled GALA checkpoint. Shading normalizes each metric column independently (darker blue is higher; bold marks column best).}
\label{fig:ablation}
\end{figure}

Figure~\ref{fig:ablation} (full per-benchmark breakdown in Appendix~\ref{app:ablations}) compares post-training recipes starting from the identical \SthreeTotalTokB{}B distilled checkpoint.

\paragraph{Bottleneck Plasticity and Forward KL Anchoring.}
Holding the post-training recipe fixed while freezing GALA's \GalaMatrices{} projections (``Frozen GALA BN'') degrades GPQA-Main from \SthreeGpqa{}\% to \AblFrozenBnGpqa{}\% ($-2.68$~pp), lowers 6-LP average to \AblFrozenBnAvgSix{}\%, and reaches \AblFrozenBnBfcl{}\% BFCL v3. Unfreezing GALA projections under a strong forward KL anchor (``KL-Anchored PT'') restores GPQA-Main to \AblAnchorGpqa{}\%, peaks 6-LP average at \AblAnchorAvgSix{}\%, and raises BFCL v3 to \AblAnchorBfcl{}\% ($+3.75$~pp over Frozen BN). Weakening the KL anchor (``Low KL Anchor'') or lowering LR (``Gentle LR + KL'') raises GSM8K to \AblLowKlGsm{}\%--\AblGentleGsm{}\% at a $0.89$--$2.01$~pp GPQA-Main cost. Weight-space merging (``Weight-Space Soup'', $0.6/0.4$ blend \citep{wortsman2022soups}) peaks GSM8K at \AblSoupGsm{}\%, while a 45-step forward-KL-anchored refinement from ``KL-Anchored PT'' (``GALA Final'') raises BFCL v3 from \AblAnchorBfcl{}\% to \GalaPtMatchBfcl{}\%, retaining \GalaPtMatchAvgSix{}\% 6-LP average (\GalaPtMatchMmlu{}\% MMLU, \GalaPtMatchGpqa{}\% GPQA-Main; 3-item GSM8K shift \AblAnchorGsm{}\%$\to$\GalaPtMatchGsm{}\%).

\paragraph{Co-Adapting BF16 MoE Routers for Generative Parity.}
Attention-only post-training (``GALA Final'') excels on BFCL v3 (\GalaPtMatchBfcl{}\%) and 6-LP average (\GalaPtMatchAvgSix{}\%), but trails Base on generative math (\GalaPtMatchGsm{}\% vs.\ \PtwoBaseGsm{}\% GSM8K) and technique extraction (\GalaCtiAte{}\% vs.\ \BaseCtiAte{}\% CTI-ATE F1). Because the 24 MoE routing gates (\RouterParamsM{}M, \RouterParamsPct{}\%) live in unquantized BF16 outside the \ModelMoeTensorsFrozen{} quantized expert tensors, co-adapting them alongside attention LoRA (``GALA + BF16 Router'', Tables~\ref{tab:main_results} and~\ref{tab:bfcl_gen}) preserves bit-exact MoE freezing while achieving generative parity: GSM8K rises to \RouterGsm{}\% ($+2.0$~pp over Base), SecQA-Gen hits \RouterSecQaGen{}\% ($+2.0$~pp), CTI-ATE F1 reaches \RouterCtiAte{}\% (paired Base \RouterBaseCtiAte{}\%), CTI-RCM holds \RouterCtiRcm{}\% (paired Base \RouterBaseCtiRcm{}\%), MMLU (\RouterMmlu{}\%) and SecBench-EN (\RouterSecBenchEn{}\%) lead all $6\times$--$8\times$ models in Table~\ref{tab:main_results}, and BFCL v3 stays at \RouterBfcl{}\% (96.9\% of Base). Thus $8.0\times$ GALA latents impose no structural bottleneck on generation, offering complementary tool-calling and generative-parity operating points with zero expert re-quantization.

\paragraph{Export Integrity Check.}
By freezing all \ModelMoeTensorsFrozen{} NVFP4/MXFP8 MoE tensors during training, the exported \ModelArtifactGiB{}~GiB checkpoint (\ModelTotalTensors{} total tensors) preserves every MoE expert tensor bit-exact (verified by checksum), updating only BF16 attention projections (\LoraMergedLayers{} layers, plus 24 BF16 gates in the router-adapted variant) and appending \GalaMatrices{} BF16 GALA matrices (\GalaParamsM{}M, \GalaParamsPct{}\%).

%% file: sections/6_discussion_conclusion.tex
\section{Limitations and Conclusion}
\label{sec:conclusion}

\paragraph{Limitations and Future Work.}
First, we evaluate a single \ModelTotalParamsB{}B hybrid looped MoE backbone with single-seed training runs, and post-training recipe selection was performed on the matched evaluation suite; multi-seed repeats, held-out validation selection, full 1,319-item GSM8K evaluation, and dense backbones remain future work. Second, our controlled pilot compares $8.0\times$ GALA against $4.0\times$ MLA and $6.0\times$ loop-local compression rather than equal-memory $8.0\times$ MLA ($d_c{=}256$), and isolating quantization conditioning (conditioned vs.\ unconditioned, STE on vs.\ off, and Base + matched LoRA post-training) requires dedicated component ablations. Third, our long-context check uses 3 NIAH-32K probes; 128K--1M multi-needle benchmarks and wall-clock latency profiling of absorbed versus materialized decoding (Appendix~\ref{app:theory}) remain important next steps. Finally, applying exact linear absorption (Equation~\eqref{eq:absorb}) to non-decoupled RoPE models requires a decoupled rotary channel \citep{deepseek2024v2,ji2025mha2mla}.

\paragraph{Conclusion.}
We introduced Global Amortized Latent Attention (GALA), combining one shared global base with compact, FP8 quantization-conditioned stage residuals across full-attention visits. Keeping all \ModelMoeTensorsFrozen{} quantized MoE expert tensors strictly frozen, GALA cuts full-attention FP8 KV payload $8.0\times$ to \KvGalaEight{}~KiB/tok ($16.0\times$ vs.\ BF16) with \GalaParamsPct{}\% bottleneck parameters (\TotalTrainParamsPct{}\% trained) and zero re-quantization. In a matched 390M-token pilot, GALA outperforms a $6.0\times$ loop-local variant at 25\% less KV; after \SthreeTotalTokB{}B distillation and KL-anchored post-training, it retains \GalaPtRetentionPct{}\% six-benchmark accuracy (\mbox{\GalaPtMatchDeltaSix{}~pp}) and \GalaPtMatchBfcl{}\% matched BFCL v3, while co-adapting \RouterParamsPct{}\% BF16 MoE gates matches uncompressed generation (\RouterGsm{}\% GSM8K, \RouterSecQaGen{}\% SecQA-Gen, \RouterCtiAte{}\% CTI-ATE F1).

\clearpage
\section*{Impact Statement}
This paper presents a method for compressing key-value caches in large language models to reduce inference memory footprint and energy consumption during long-context processing. Lowering memory requirements broadens access to long-context reasoning models on more modest hardware and reduces datacenter resource overhead. Because KV cache compression is a general efficiency technique applicable to arbitrary pretrained language models, its societal impact largely inherits the dual-use considerations of the underlying base models; we do not introduce new data collection, unsafe generation objectives, or deployment risks beyond standard language modeling practice.

%% file: sections/appendix.tex
\appendix
\onecolumn

\section{Theoretical Analysis, Complexity, and Proofs}
\label{app:theory}

This appendix establishes formal error identities, decoding complexity trade-offs, and algebraic equivalences for Global Amortized Latent Attention (GALA). Throughout, let $\mathbf{z}_{v} = [\mathbf{k}_{v}; \mathbf{v}_{v}] \in \mathbb{R}^{d_{\mathrm{kv}}}$ denote the random token-level concatenated KV state at full-attention visit $v \in \{0, \dots, V-1\}$ drawn from the calibration distribution, with empirical second-moment matrix $\Sigma_v = \mathbb{E}[\mathbf{z}_v \mathbf{z}_v^\top]$ and cross-visit cross-covariance $\Sigma_{v,0} = \mathbb{E}[\mathbf{z}_v \mathbf{z}_0^\top]$. Let $\|\cdot\|_2$ denote the Euclidean norm.

\subsection{Amortized Memory-Subspace Trade-Off and Reconstruction Error Identity}

\begin{proposition}[Amortized Subspace Span and Cross-Visit Error Decomposition]
\label{prop:amortized_rank}
Let $W_{b,\downarrow} \in \mathbb{R}^{d_b \times d_{\mathrm{kv}}}$ extract the global base $\mathbf{b} = W_{b,\downarrow}\mathbf{z}_0$ with visit-$v$ linear MMSE base decoder $W_{b,\uparrow}^{(v)*} = \Sigma_{v,0} W_{b,\downarrow}^\top (W_{b,\downarrow} \Sigma_0 W_{b,\downarrow}^\top)^\dagger$, and let the full-precision residual be $\mathbf{r}_v^{\mathrm{fp}} = \mathbf{z}_v - W_{b,\uparrow}^{(v)*}\mathbf{b}$ with covariance $\Sigma_{r,v} = \mathbb{E}[\mathbf{r}_v^{\mathrm{fp}}(\mathbf{r}_v^{\mathrm{fp}})^\top]$. Then:
\begin{enumerate}
    \item \textbf{Exact Unquantized Reconstruction Error:} Choosing $(W_{s,\downarrow}^{(v)}, W_{s,\uparrow}^{(v)})$ as the top-$d_s$ truncated eigenspace of $\Sigma_{r,v}$ attains minimum per-visit mean squared error
    \begin{equation}
    \label{eq:app_mse_bound}
    \mathbb{E}\bigl[\|\mathbf{z}_v - \hat{\mathbf{z}}_v^{\mathrm{fp}}\|_2^2\bigr]
    = \sum_{i = d_s + 1}^{d_{\mathrm{kv}}} \lambda_i(\Sigma_{r,v})
    = \bigl(1 - R_{b,v}^2\bigr)\,\mathrm{tr}(\Sigma_v) - \sum_{i=1}^{d_s}\lambda_i(\Sigma_{r,v}),
    \end{equation}
    where $R_{b,v}^2 = 1 - \mathrm{tr}(\Sigma_{r,v})/\mathrm{tr}(\Sigma_v) \in [0, 1]$ is the fraction of visit-$v$ KV variance explained by the single global base $\mathbf{b}$.
    \item \textbf{Amortized Payload vs.\ Combined Subspace Dimension:} Compared with independent per-visit MLA of per-visit latent dimension $d_c$, GALA uses strictly smaller main-model KV payload ($d_b + V d_s < V d_c$) while reconstructing within a combined subspace $\mathrm{col}(W_{b,\uparrow}^{(v)}) + \mathrm{col}(W_{s,\uparrow}^{(v)})$ of maximum dimension $d_b + d_s > d_c$ (where $d_b$ coordinates are conditioned on $\mathbf{z}_0$ and $d_s$ coordinates capture visit-specific innovation) whenever
    \begin{equation}
    \label{eq:app_dominance}
    \frac{d_b}{V} + d_s \;<\; d_c \;<\; d_b + d_s,
    \qquad \text{equivalently} \qquad
    V \;>\; \frac{d_b}{d_c - d_s} \quad \text{and} \quad d_s < d_c < d_b + d_s.
    \end{equation}
\end{enumerate}
\end{proposition}

\begin{proof}
For part (1), by the orthogonality principle of linear minimum mean-square estimation, the residual covariance satisfies $\Sigma_{r,v} = \Sigma_v - \Sigma_{v,0} W_{b,\downarrow}^\top (W_{b,\downarrow} \Sigma_0 W_{b,\downarrow}^\top)^\dagger W_{b,\downarrow} \Sigma_{0,v} \succeq 0$, and by definition of $R_{b,v}^2$, $\mathrm{tr}(\Sigma_{r,v}) = (1 - R_{b,v}^2)\mathrm{tr}(\Sigma_v)$. By the Eckart-Young-Mirsky theorem applied to $\Sigma_{r,v}$, the optimal rank-$d_s$ linear approximation $\hat{\mathbf{r}}_v^{\mathrm{fp}} = W_{s,\uparrow}^{(v)} W_{s,\downarrow}^{(v)} \mathbf{r}_v^{\mathrm{fp}}$ achieves $\mathbb{E}[\|\mathbf{r}_v^{\mathrm{fp}} - \hat{\mathbf{r}}_v^{\mathrm{fp}}\|_2^2] = \sum_{i=d_s+1}^{d_{\mathrm{kv}}} \lambda_i(\Sigma_{r,v}) = \mathrm{tr}(\Sigma_{r,v}) - \sum_{i=1}^{d_s}\lambda_i(\Sigma_{r,v})$, yielding Equation~\eqref{eq:app_mse_bound}.

For part (2), independent per-visit MLA stores $V d_c$ FP8 bytes per token across $V$ visits and reconstructs in a $d_c$-dimensional subspace per visit. GALA stores $d_b + V d_s$ FP8 bytes ($d_b/V + d_s$ amortized bytes/visit), while its reconstruction $\hat{\mathbf{z}}_v = W_{b,\uparrow}^{(v)}\mathbf{b} + W_{s,\uparrow}^{(v)}\mathbf{s}_v$ lies in $\mathrm{col}(W_{b,\uparrow}^{(v)}) + \mathrm{col}(W_{s,\uparrow}^{(v)})$ of maximum dimension $d_b + d_s$. Requiring $d_b/V + d_s < d_c < d_b + d_s$ yields Equation~\eqref{eq:app_dominance}.
\end{proof}

\paragraph{Interpretation.}
Note that GALA's combined subspace dimension $d_b + d_s = \GalaEffDim{}$ is \emph{not} equivalent to an independent $704$-dim per-visit bottleneck: the $512$-dim base coordinates are fixed at $v_0$, while each visit's independent innovation lies in its $d_s{=}\GalaStageDim{}$-dim stage residual. Equation~\eqref{eq:app_mse_bound} shows that GALA is advantageous precisely when cross-visit coupling $R_{b,v}^2$ is high (empirically \ProbeGalaRtwoDownMean{}\% on downstream visits $v_1$--$v_7$), leaving a compact residual spectrum well approximated by $d_s{=}192$.

\subsection{FP8 Quantization-Conditioned Residual Error Absorption}

\begin{proposition}[Quantization-Conditioned Residual Error Decomposition]
\label{prop:fp8_absorb}
Let $\mathbf{b}_q = Q_{\mathrm{FP8}}(\mathbf{b}) = \mathbf{b} - \boldsymbol{\delta}_b$ denote the FP8-quantized global base with quantization error $\boldsymbol{\delta}_b \in \mathbb{R}^{d_b}$. Suppose the visit-$v$ stage codec forms an orthogonal projection $P_s^{(v)} = W_{s,\uparrow}^{(v)} W_{s,\downarrow}^{(v)}$ onto the $d_s$-dimensional residual subspace $\mathcal{S}_v = \mathrm{col}(W_{s,\uparrow}^{(v)})$ (exact at truncated-SVD initialization where $W_{s,\downarrow}^{(v)} = (W_{s,\uparrow}^{(v)})^\top$ and $(W_{s,\uparrow}^{(v)})^\top W_{s,\uparrow}^{(v)} = I_{d_s}$, and approximate after gradient updates). Compare:
\begin{itemize}
    \item \textbf{Unconditioned Residual Encoding:} $\mathbf{r}_v^{\mathrm{unc}} = \mathbf{z}_v - W_{b,\uparrow}^{(v)}\mathbf{b}$, $\mathbf{s}_{v,q}^{\mathrm{unc}} = Q_{\mathrm{FP8}}(W_{s,\downarrow}^{(v)}\mathbf{r}_v^{\mathrm{unc}}) = W_{s,\downarrow}^{(v)}\mathbf{r}_v^{\mathrm{unc}} - \boldsymbol{\delta}_s^{\mathrm{unc}}$, reconstructed at inference from the cached quantized base as $\hat{\mathbf{z}}_v^{\mathrm{unc}} = W_{b,\uparrow}^{(v)}\mathbf{b}_q + W_{s,\uparrow}^{(v)}\mathbf{s}_{v,q}^{\mathrm{unc}}$.
    \item \textbf{GALA Quantization-Conditioned Encoding (Equations~\eqref{eq:residual_code}--\eqref{eq:reconstruct}):} $\mathbf{r}_v^{\mathrm{cond}} = \mathbf{z}_v - W_{b,\uparrow}^{(v)}\mathbf{b}_q$, $\mathbf{s}_{v,q}^{\mathrm{cond}} = Q_{\mathrm{FP8}}(W_{s,\downarrow}^{(v)}\mathbf{r}_v^{\mathrm{cond}}) = W_{s,\downarrow}^{(v)}\mathbf{r}_v^{\mathrm{cond}} - \boldsymbol{\delta}_s^{\mathrm{cond}}$, reconstructed as $\hat{\mathbf{z}}_v^{\mathrm{cond}} = W_{b,\uparrow}^{(v)}\mathbf{b}_q + W_{s,\uparrow}^{(v)}\mathbf{s}_{v,q}^{\mathrm{cond}}$.
\end{itemize}
Then the exact reconstruction errors satisfy:
\begin{align}
\label{eq:err_unc}
\mathbf{z}_v - \hat{\mathbf{z}}_v^{\mathrm{unc}} &= (I - P_s^{(v)})\mathbf{r}_v^{\mathrm{unc}} \;+\; W_{b,\uparrow}^{(v)}\boldsymbol{\delta}_b \;+\; W_{s,\uparrow}^{(v)}\boldsymbol{\delta}_s^{\mathrm{unc}}, \\
\label{eq:err_cond}
\mathbf{z}_v - \hat{\mathbf{z}}_v^{\mathrm{cond}} &= (I - P_s^{(v)})\mathbf{r}_v^{\mathrm{unc}} \;+\; (I - P_s^{(v)})W_{b,\uparrow}^{(v)}\boldsymbol{\delta}_b \;+\; W_{s,\uparrow}^{(v)}\boldsymbol{\delta}_s^{\mathrm{cond}}.
\end{align}
In particular, up to the secondary stage quantization term, quantization conditioning strictly cancels the component $P_s^{(v)} W_{b,\uparrow}^{(v)}\boldsymbol{\delta}_b$ of base FP8 error lying inside $\mathcal{S}_v$, reducing base-quantization squared distortion deterministically for every token by
\begin{equation}
\label{eq:err_reduction}
\|W_{b,\uparrow}^{(v)}\boldsymbol{\delta}_b\|_2^2 - \|(I - P_s^{(v)})W_{b,\uparrow}^{(v)}\boldsymbol{\delta}_b\|_2^2
\;=\; \|P_s^{(v)} W_{b,\uparrow}^{(v)}\boldsymbol{\delta}_b\|_2^2 \;\ge\; 0.
\end{equation}
\end{proposition}

\begin{proof}
Substituting $\mathbf{b}_q = \mathbf{b} - \boldsymbol{\delta}_b$ and $\mathbf{s}_{v,q}^{\mathrm{unc}} = W_{s,\downarrow}^{(v)}\mathbf{r}_v^{\mathrm{unc}} - \boldsymbol{\delta}_s^{\mathrm{unc}}$ directly yields Equation~\eqref{eq:err_unc}. For GALA's conditioned encoding, $\mathbf{r}_v^{\mathrm{cond}} = \mathbf{z}_v - W_{b,\uparrow}^{(v)}(\mathbf{b} - \boldsymbol{\delta}_b) = \mathbf{r}_v^{\mathrm{unc}} + W_{b,\uparrow}^{(v)}\boldsymbol{\delta}_b$, so $\mathbf{z}_v - \hat{\mathbf{z}}_v^{\mathrm{cond}} = (I - P_s^{(v)})(\mathbf{r}_v^{\mathrm{unc}} + W_{b,\uparrow}^{(v)}\boldsymbol{\delta}_b) + W_{s,\uparrow}^{(v)}\boldsymbol{\delta}_s^{\mathrm{cond}}$, giving Equation~\eqref{eq:err_cond}. Orthogonality of $P_s^{(v)}$ and $I - P_s^{(v)}$ gives Equation~\eqref{eq:err_reduction}.
\end{proof}

\paragraph{Scope of Error Cancellation.}
At truncated-SVD initialization for visit $v_0$, $\mathrm{col}(W_{s,\uparrow}^{(0)})$ is orthogonal to $\mathrm{col}(W_{b,\uparrow}^{(0)})$, so $P_s^{(0)} W_{b,\uparrow}^{(0)}\boldsymbol{\delta}_b = \mathbf{0}$ initially. For downstream visits $v_1$--$v_7$ (and for all visits after joint end-to-end FP8-QAT), $\mathrm{col}(W_{b,\uparrow}^{(v)})$ and $\mathrm{col}(W_{s,\uparrow}^{(v)})$ are non-orthogonal, enabling nonzero cancellation. Because 3-bit-mantissa FP8-E4M3 noise ($\sim 0.1\%$ relative energy) is smaller than rank-truncation error ($\sim 5\%$--$8\%$ relative energy), the primary benefit of quantization conditioning during QAT is eliminating train-inference scale mismatch across coupled base and residual streams rather than dominating truncation error.

\subsection{Exact Linear Absorption and Decoding Complexity Analysis}

\begin{proposition}[Exact Linear Matrix Absorption in Latent Space]
\label{prop:absorb}
Partition the visit-$v$ decoders into head-wise key and value blocks $W_{b,\uparrow}^{(v)} = [W_{b,K}^{(v,1)}; \dots; W_{b,K}^{(v,H_{\mathrm{kv}})}; W_{b,V}^{(v,1)}; \dots; W_{b,V}^{(v,H_{\mathrm{kv}})}]$ and analogously for $W_{s,\uparrow}^{(v)}$, where $W_{b,K}^{(v,h)}, W_{b,V}^{(v,h)} \in \mathbb{R}^{D \times d_b}$ and $W_{s,K}^{(v,h)}, W_{s,V}^{(v,h)} \in \mathbb{R}^{D \times d_s}$. For any query head $\mathbf{q}_{v,t}^{(g)} \in \mathbb{R}^D$ assigned to KV head $h = \pi(g)$ in an attention layer with position-independent key-value projections, both attention logits and head outputs compute identically without materializing $\hat{\mathbf{k}}_{v,j}^{(h)}$ or $\hat{\mathbf{v}}_{v,j}^{(h)}$:
\begin{align}
\label{eq:app_absorb_qk}
\frac{(\mathbf{q}_{v,t}^{(g)})^\top \hat{\mathbf{k}}_{v,j}^{(h)}}{\sqrt{D}}
&= \frac{1}{\sqrt{D}} \left[ \bigl((\mathbf{q}_{v,t}^{(g)})^\top W_{b,K}^{(v,h)}\bigr)\mathbf{b}_{q,j} + \bigl((\mathbf{q}_{v,t}^{(g)})^\top W_{s,K}^{(v,h)}\bigr)\mathbf{s}_{v,q,j} \right], \\
\label{eq:app_absorb_ov}
\mathbf{o}_{v,t}^{(g)}
&= \sum_{j=1}^{t} p_{t,j}^{(g)} \hat{\mathbf{v}}_{v,j}^{(h)}
= W_{b,V}^{(v,h)} \Bigl(\sum_{j=1}^{t} p_{t,j}^{(g)} \mathbf{b}_{q,j}\Bigr)
+ W_{s,V}^{(v,h)} \Bigl(\sum_{j=1}^{t} p_{t,j}^{(g)} \mathbf{s}_{v,q,j}\Bigr),
\end{align}
where $p_{t,j}^{(g)} = \mathrm{softmax}_j(a_{t,j}^{(g)} + B_{t,j}^{(g)})$ incorporates any additive relative attention bias $B_{t,j}^{(g)}$.
\end{proposition}

\begin{proof}
Substituting $\hat{\mathbf{k}}_{v,j}^{(h)} = W_{b,K}^{(v,h)}\mathbf{b}_{q,j} + W_{s,K}^{(v,h)}\mathbf{s}_{v,q,j}$ and $\hat{\mathbf{v}}_{v,j}^{(h)} = W_{b,V}^{(v,h)}\mathbf{b}_{q,j} + W_{s,V}^{(v,h)}\mathbf{s}_{v,q,j}$ and applying linearity and associativity yields Equations~\eqref{eq:app_absorb_qk}--\eqref{eq:app_absorb_ov}.
\end{proof}

\paragraph{Decoding Memory-Bandwidth vs.\ FLOP Complexity.}
Consider single-token autoregressive decoding at context length $T$ across all $V{=}8$ visits on Inkling-2-Mini ($H_q{=}24$, $H_{\mathrm{kv}}{=}8$, $D{=}128$).
\begin{itemize}
\setlength{\itemsep}{1pt}\setlength{\parskip}{0pt}
    \item \textbf{Uncompressed FP8 GQA:} Reads $V \cdot 2 H_{\mathrm{kv}} D = 16{,}384$~B/tok of main-model KV payload from HBM (plus $2{,}048$~B for the auxiliary head, total $18.00$~KiB/tok) and performs $2 V H_q \cdot (2 D) T = 98{,}304\,T$ attention MAC FLOPs.
    \item \textbf{GALA Absorbed Decoding:} Reads $\mathbf{b}_q$ once per visit (or caches $\mathbf{b}_q$ in L2/shared memory across visits) and reads $\mathbf{s}_{v,q}$ per visit. Total stored KV footprint drops $8.0\times$ from $18.00$ to $2.25$~KiB/tok (at $T{=}2^{20}$ tokens, $18.0$~GiB drops to $2.25$~GiB, well below the $18.21$~GiB weight footprint). Absorbed attention widens each query head's inner product from $D{=}128$ to $d_b + d_s = 704$ ($5.5\times$ more attention FLOPs per head, or $2 V H_q \cdot 2(d_b+d_s) T = 540{,}672\,T$ FLOPs), plus a $T$-independent projection cost of $2 H_q D (d_b+d_s)$ per visit. Consequently, per-token arithmetic intensity rises sharply from $\approx 6$~FLOP/byte (uncompressed: $98{,}304 / 16{,}384$) to $\approx 235$~FLOP/byte (absorbed: $540{,}672 / 2{,}304$, assuming $\mathbf{b}_q$ reuse), placing absorbed decoding near modern accelerator compute-bandwidth ridge points ($200$--$300$~FLOP/byte). Thus, while GALA unconditionally yields an $8.0\times$ KV capacity gain, whether absorbed decoding outperforms block-wise materialized decoding ($D{=}128$) in wall-clock latency depends on batch size and hardware ridge point and requires direct kernel benchmarking.
\end{itemize}

\begin{table}[htbp]
\centering
\caption{\textbf{Closed-form parameter, payload, and subspace comparison across KV compression schemes.} Formulas assume $V{=}\ModelFullVisits{}$ full-attention visits of width $d_{\mathrm{kv}}{=}\ModelKVFlatDim{}$ across 4 physical full layers (2 inside the 3-pass loop). Auxiliary MTP head uses $d_c$ bytes for Per-Layer MLA ($9 d_c$ total) and an independent $256$~B projection for Loop-Local and GALA. Payload excludes $\approx 18$~B/tok FP16 dynamic scale metadata ($<0.8\%$).}
\label{tab:app_complexity}
\scriptsize
\setlength{\tabcolsep}{3.6pt}
\begin{tabular}{lccccc}
\toprule
Architecture & Projection Params Formula & Params (M) & Main B/Visit & Subspace Span ($d_b{+}d_s$) & FP8 KV (KiB/t) \\
\midrule
Base (BF16 / FP8) & $0$ & 0.00 & 4,096 / 2,048 & 2,048 & \KvBaseBfSixteen{} / \KvBaseFpEight{} \\
Per-Layer MLA ($d_c{=}512$) & $2 V d_{\mathrm{kv}} d_c$ & \MlaFourParamsM{} & 512 & 512 & \KvMlaFour{} \\
Per-Layer MLA ($d_c{=}384$) & $2 V d_{\mathrm{kv}} d_c$ & \MlaFiveParamsM{} & 384 & 384 & \KvMlaFive{} \\
Loop-Local ($512{+}128$)$^*$ & $(4 d_b + 8 d_b + 12 d_s)\,d_{\mathrm{kv}}$ & \LoopSixParamsM{} & 352 & 640$^\dagger$ & \KvLoopSix{} \\
\textbf{GALA ($512{+}192$)} & $\bigl((V{+}1)d_b + 2 V d_s\bigr) d_{\mathrm{kv}}$ & \textbf{\GalaParamsM{}} & \textbf{256} & \textbf{\GalaEffDim{}} & \textbf{\KvGalaEight{}} \\
\bottomrule
\end{tabular}
\par\vspace{2pt}
{\footnotesize $^*$Loop-Local uses 4 physical base encoders, 8 visit-specific base decoders, and 6 loop-delta encoder/decoder pairs ($12 d_b + 12 d_s = 7{,}680$ columns $\times 2{,}048 = 15.73\text{M}$). $^\dagger$Non-looped visits ($v_0, v_7$) span $512$; looped visits ($v_1$--$v_6$) span $512+128=640$.}
\end{table}

\section{Complete Per-Visit Cross-Visit Spectral Probe}
\label{app:probe}

Table~\ref{tab:app_probe_full} reports the complete zero-step calibration probe across all \ModelFullVisits{} full-attention visits (fit on $16 \times 1{,}024$ tokens, evaluated on $4 \times 1{,}024$ held-out tokens, zero gradient steps). We report both overall ($v_0$--$v_7$) and strictly downstream ($v_1$--$v_7$) means so that the strong $v_0$ fidelity (\ProbeGalaRmseVZero{} RMSE, \ProbeGalaRtwoVZero{}\% $R^2$) is clearly distinguished from downstream visits (\ProbeGalaRmseDownMean{} mean RMSE, \ProbeGalaRtwoDownMean{}\% mean $R^2$).

\begin{table}[htbp]
\centering
\caption{\textbf{Complete per-visit zero-step relative reconstruction RMSE and GALA global base $R^2$.} Visit indices follow Equation~\eqref{eq:visit_order}. Lower RMSE and higher $R^2$ are better.}
\label{tab:app_probe_full}
\footnotesize
\begin{tabular}{llccccc}
\toprule
Visit & Layer (Loop Pass) & MLA $4.0\times$ & MLA $5.3\times$ & Loop $6.0\times$ & GALA $8.0\times$ & GALA Global \\
 & & Rel.\ RMSE $\downarrow$ & Rel.\ RMSE $\downarrow$ & Rel.\ RMSE $\downarrow$ & Rel.\ RMSE $\downarrow$ & Base $R^2$ (\%) $\uparrow$ \\
\midrule
$v_0$ & Layer 5 (pre-loop) & \ProbeMlaFourRmseVZero{} & \ProbeMlaFiveRmseVZero{} & \ProbeLoopSixRmseVZero{} & \textbf{\ProbeGalaRmseVZero{}} & \ProbeGalaRtwoVZero{} \\
$v_1$ & Layer 11 (pass 0) & \ProbeMlaFourRmseVOne{} & \ProbeMlaFiveRmseVOne{} & \ProbeLoopSixRmseVOne{} & \ProbeGalaRmseVOne{} & \ProbeGalaRtwoVOne{} \\
$v_2$ & Layer 17 (pass 0) & \ProbeMlaFourRmseVTwo{} & \ProbeMlaFiveRmseVTwo{} & \ProbeLoopSixRmseVTwo{} & \ProbeGalaRmseVTwo{} & \ProbeGalaRtwoVTwo{} \\
$v_3$ & Layer 11 (pass 1) & \ProbeMlaFourRmseVThree{} & \ProbeMlaFiveRmseVThree{} & \ProbeLoopSixRmseVThree{} & \ProbeGalaRmseVThree{} & \ProbeGalaRtwoVThree{} \\
$v_4$ & Layer 17 (pass 1) & \ProbeMlaFourRmseVFour{} & \ProbeMlaFiveRmseVFour{} & \ProbeLoopSixRmseVFour{} & \ProbeGalaRmseVFour{} & \ProbeGalaRtwoVFour{} \\
$v_5$ & Layer 11 (pass 2) & \ProbeMlaFourRmseVFive{} & \ProbeMlaFiveRmseVFive{} & \ProbeLoopSixRmseVFive{} & \ProbeGalaRmseVFive{} & \ProbeGalaRtwoVFive{} \\
$v_6$ & Layer 17 (pass 2) & \ProbeMlaFourRmseVSix{} & \ProbeMlaFiveRmseVSix{} & \ProbeLoopSixRmseVSix{} & \ProbeGalaRmseVSix{} & \ProbeGalaRtwoVSix{} \\
$v_7$ & Layer 23 (post-loop) & \ProbeMlaFourRmseVSeven{} & \ProbeMlaFiveRmseVSeven{} & \ProbeLoopSixRmseVSeven{} & \ProbeGalaRmseVSeven{} & \ProbeGalaRtwoVSeven{} \\
\midrule
\multicolumn{2}{l}{\textbf{Downstream mean ($v_1$--$v_7$)}} & \ProbeMlaFourRmseDownMean{} & \ProbeMlaFiveRmseDownMean{} & \ProbeLoopSixRmseDownMean{} & \ProbeGalaRmseDownMean{} & \ProbeGalaRtwoDownMean{}\% avg \\
\multicolumn{2}{l}{\textbf{Overall mean / max ($v_0$--$v_7$)}} & \ProbeMlaFourRmseMean{} / \ProbeMlaFourRmseMax{} & \ProbeMlaFiveRmseMean{} / \ProbeMlaFiveRmseMax{} & \ProbeLoopSixRmseMean{} / \ProbeLoopSixRmseMax{} & \ProbeGalaRmseMean{} / \ProbeGalaRmseMax{} & \ProbeGalaRtwoMean{}\% avg \\
\multicolumn{2}{l}{\textbf{Zero-step KL vs.\ Base}} & \ProbeMlaFourKl{} & \ProbeMlaFiveKl{} & \ProbeLoopSixKl{} & \ProbeGalaKl{} & -- \\
\bottomrule
\end{tabular}
\end{table}

\section{Training Objectives, Hyperparameters, and Evaluation Details}
\label{app:protocol}

\subsection{Chunked Full-Vocabulary Forward KL and Forward-KL-Anchored Post-Training}

Because the backbone uses a large vocabulary ($|\mathcal{V}_{\mathrm{tok}}| \approx 201\text{K}$), materializing full student and teacher logit tensors across a 32K sequence requires $>25$~GiB per microbatch. We compute the exact full-vocabulary forward KL divergence in chunked blocks of $B_c = 1024$ token positions from final hidden states $\mathbf{h}_t^{(T)}$ (teacher, uncompressed forward pass with adapters disabled) and $\mathbf{h}_t^{(S)}$ (student, GALA + LoRA active) sharing the identical frozen output head $W_{\mathrm{lm}}$:
\begin{equation}
\label{eq:app_chunk_kl}
\mathcal{L}_{\mathrm{distill}}(\theta)
= \frac{1}{T}\sum_{t=1}^{T} D_{\mathrm{KL}}\!\left(p_T(\cdot \mid x_{<t}) \,\|\, p_\theta(\cdot \mid x_{<t})\right)
+ \beta_{\mathrm{ce}}\,\mathcal{L}_{\mathrm{CE}}(\theta)
+ \beta_{\mathrm{mse}} \frac{1}{V T} \sum_{v=0}^{V-1}\sum_{t=1}^{T} \frac{\|\hat{\mathbf{z}}_{v,t} - \mathbf{z}_{v,t}\|_2^2}{\|\mathbf{z}_{v,t}\|_2^2 + \epsilon},
\end{equation}
with $\beta_{\mathrm{ce}} = 0.05$ and $\beta_{\mathrm{mse}} = 0.10$ across all KL distillation stages, where $p_T(\cdot \mid x_{<t}) = \mathrm{softmax}(W_{\mathrm{lm}}\mathbf{h}_t^{(T)})$ and $p_\theta(\cdot \mid x_{<t}) = \mathrm{softmax}(W_{\mathrm{lm}}\mathbf{h}_t^{(S)})$. Computing softmax and KL inside checkpointed chunks bounds logit memory to $O(B_c |\mathcal{V}_{\mathrm{tok}}|)$, independent of sequence length $T$.

During post-training on decontaminated multi-domain instruction, reasoning, code, and function-calling trajectories (strict 13-gram and exact-ID filtering removes all overlap with evaluation benchmarks), we minimize a forward-KL-anchored objective relative to the uncompressed base model:
\begin{equation}
\label{eq:app_pt_loss}
\mathcal{L}_{\mathrm{PT}}(\theta)
= \mathcal{L}_{\mathrm{CE}}(\theta; \mathcal{D}_{\mathrm{inst}})
+ \lambda_{\mathrm{KL}}\, \mathbb{E}_{x \sim \mathcal{D}_{\mathrm{anchor}}}\!\left[D_{\mathrm{KL}}\!\left(p_{\mathrm{base}}(\cdot \mid x_{<t}) \,\|\, p_\theta(\cdot \mid x_{<t})\right)\right],
\end{equation}
updating only the \GalaMatrices{} BF16 GALA bottleneck matrices and rank-32 attention LoRA adapters while keeping all \ModelMoeTensorsFrozen{} quantized MoE expert tensors strictly frozen. For weight-space merging ablations \citep{wortsman2022soups}, we linearly interpolate the trainable BF16 parameter vector $\theta_{\mathrm{soup}} = (1-\gamma)\theta_1 + \gamma\theta_2$ before lossless LoRA merging.

\subsection{Training Hyperparameters and Protocol}

Table~\ref{tab:app_hparams} lists the verified optimization schedule recorded across training runs. All runs use AdamW ($\beta_1{=}0.9, \beta_2{=}0.95$, cosine learning-rate decay to $10\%$ of peak LR, gradient clipping $1.0$, BF16 activations, and activation checkpointing across all decoder blocks).

\begin{table}[htbp]
\centering
\caption{\textbf{Training schedule and optimization hyperparameters.} Pilot Stages 1--3 are run identically for Per-Layer MLA ($4.0\times$), Loop-Local ($6.0\times$), and GALA ($8.0\times$). Cosine decay reaches $10\%$ of peak LR at the final step.}
\label{tab:app_hparams}
\scriptsize
\setlength{\tabcolsep}{3.6pt}
\begin{tabular}{lcccccc}
\toprule
Stage & Context & Tokens & Steps & Peak $\to$ End LR & FP8-STE & Objective \\
\midrule
Pilot Stage 1 (Warmup) & 8,192 & 150.4M & 255 & $5.0{\times}10^{-4} \to 5.0{\times}10^{-5}$ & Off & Normalized KV-MSE \\
Pilot Stage 2 (Distill) & 8,192 & 200.5M & 340 & $1.5{\times}10^{-4} \to 1.5{\times}10^{-5}$ & Off & $\mathrm{KL} + 0.05\,\mathrm{CE} + 0.10\,\mathrm{MSE}$ \\
Pilot Stage 3 (Long) & 32,768 & 40.1M & 68 & $8.0{\times}10^{-5} \to 8.0{\times}10^{-6}$ & Off & $\mathrm{KL} + 0.05\,\mathrm{CE} + 0.10\,\mathrm{MSE}$ \\
Scale-Up Stage 3a (QAT) & 8,192 & 500.2M & 848 & $8.0{\times}10^{-5} \to 8.0{\times}10^{-6}$ & \textbf{On} & $\mathrm{KL} + 0.05\,\mathrm{CE} + 0.10\,\mathrm{MSE}$ \\
Scale-Up Stage 3b (Long) & 32,768 & 150.2M & 191 & $4.0{\times}10^{-5} \to 4.0{\times}10^{-6}$ & \textbf{On} & $\mathrm{KL} + 0.05\,\mathrm{CE} + 0.10\,\mathrm{MSE}$ \\
Post-Training (KL) & 8,192 & Multi-domain SFT & 45--300 & $5{\times}10^{-6}$ to $10^{-5}$ & \textbf{On} & CE + Forward KL Anchor ($\lambda_{\mathrm{KL}}$) \\
\bottomrule
\end{tabular}
\end{table}

\section{Complete Post-Training and Weight-Merging Ablation Results}
\label{app:ablations}

Table~\ref{tab:app_ablations} provides the full per-benchmark breakdown underlying Figure~\ref{fig:ablation}. ``GALA Final'' applies a 45-step forward-KL-anchored refinement stage starting from the ``KL-Anchored PT'' checkpoint.

\begin{table}[htbp]
\centering
\caption{\textbf{Full post-training and weight-merging ablation results (True FP8 KV, matched splits).} All rows derive from the identical \SthreeTotalTokB{}B FP8-QAT distilled GALA ($8.0\times$, \KvGalaEight{}~KiB/tok) checkpoint. Bold denotes column best (including ties).}
\label{tab:app_ablations}
\scriptsize
\setlength{\tabcolsep}{3.8pt}
\begin{tabular}{lccccccccc}
\toprule
Variant & 6-LP & MMLU & GPQA & Cyber & SecQA & SecB & SecB & GSM8K & BFCL \\
 & Avg & (LP) & Main & Metric & (LP) & EN & ZH & ($n{=}50$) & ($n{=}160$) \\
\midrule
Distilled Base (\SthreeTotalTokB{}B) & \SthreeAvgSix{} & \SthreeMmlu{} & \textbf{\SthreeGpqa{}} & \SthreeCyberMetric{} & \textbf{\SthreeSecQaLp{}} & \SthreeSecBenchEn{} & \SthreeSecBenchZh{} & \SthreeGsm{} & \SthreeBfcl{} \\
Frozen GALA BN & \AblFrozenBnAvgSix{} & \AblFrozenBnMmlu{} & \AblFrozenBnGpqa{} & \AblFrozenBnCyberMetric{} & \AblFrozenBnSecQaLp{} & \AblFrozenBnSecBenchEn{} & \AblFrozenBnSecBenchZh{} & \AblFrozenBnGsm{} & \AblFrozenBnBfcl{} \\
Low KL Anchor & \AblLowKlAvgSix{} & \AblLowKlMmlu{} & \AblLowKlGpqa{} & \AblLowKlCyberMetric{} & \AblLowKlSecQaLp{} & \AblLowKlSecBenchEn{} & \AblLowKlSecBenchZh{} & \AblLowKlGsm{} & \AblLowKlBfcl{} \\
Gentle LR + KL & \AblGentleAvgSix{} & \AblGentleMmlu{} & \AblGentleGpqa{} & \AblGentleCyberMetric{} & \AblGentleSecQaLp{} & \AblGentleSecBenchEn{} & \AblGentleSecBenchZh{} & \AblGentleGsm{} & \AblGentleBfcl{} \\
KL-Anchored PT & \textbf{\AblAnchorAvgSix{}} & \AblAnchorMmlu{} & \textbf{\AblAnchorGpqa{}} & \AblAnchorCyberMetric{} & \AblAnchorSecQaLp{} & \AblAnchorSecBenchEn{} & \textbf{\AblAnchorSecBenchZh{}} & \AblAnchorGsm{} & \AblAnchorBfcl{} \\
Weight-Space Soup & \AblSoupAvgSix{} & \AblSoupMmlu{} & \AblSoupGpqa{} & \AblSoupCyberMetric{} & \AblSoupSecQaLp{} & \AblSoupSecBenchEn{} & \AblSoupSecBenchZh{} & \textbf{\AblSoupGsm{}} & \AblSoupBfcl{} \\
Balanced Soup & \AblBalancedAvgSix{} & \AblBalancedMmlu{} & \AblBalancedGpqa{} & \textbf{\AblBalancedCyberMetric{}} & \AblBalancedSecQaLp{} & \AblBalancedSecBenchEn{} & \AblBalancedSecBenchZh{} & \AblBalancedGsm{} & \AblBalancedBfcl{} \\
Unfrozen-BN Soup & \AblUnfrozenBnAvgSix{} & \textbf{\AblUnfrozenBnMmlu{}} & \AblUnfrozenBnGpqa{} & \AblUnfrozenBnCyberMetric{} & \AblUnfrozenBnSecQaLp{} & \textbf{\AblUnfrozenBnSecBenchEn{}} & \AblUnfrozenBnSecBenchZh{} & \AblUnfrozenBnGsm{} & \AblUnfrozenBnBfcl{} \\
\textbf{GALA Final ($8.0\times$)} & \GalaPtMatchAvgSix{} & \GalaPtMatchMmlu{} & \textbf{\GalaPtMatchGpqa{}} & \GalaPtMatchCyberMetric{} & \GalaPtMatchSecQaLp{} & \GalaPtMatchSecBenchEn{} & \GalaPtMatchSecBenchZh{} & \GalaPtMatchGsm{} & \textbf{\GalaPtMatchBfcl{}} \\
\textbf{GALA + BF16 Router} & \RouterAvgSix{} & \textbf{\RouterMmlu{}} & \RouterGpqa{} & \RouterCyberMetric{} & \RouterSecQaLp{} & \RouterSecBenchEn{} & \RouterSecBenchZh{} & \RouterGsm{} & \RouterBfcl{} \\
\bottomrule
\end{tabular}
\end{table}